%% file: acl_latex.tex
\pdfoutput=1
\documentclass[11pt]{article}

\usepackage[preprint]{acl}

\usepackage{times}
\usepackage{latexsym}
\usepackage[T1]{fontenc}
\usepackage[utf8]{inputenc}
\usepackage{microtype}
\usepackage{inconsolata}

\usepackage{graphicx}
\usepackage{enumitem}
\usepackage{amsmath}
\usepackage{amsthm}
\newtheorem{proposition}{Proposition}
\newtheorem{lemma}{Lemma}

\usepackage{hyperref}
\usepackage{url}
\usepackage{algorithm}
\usepackage{algpseudocode}
\usepackage{tabularx}
\usepackage{booktabs}
\usepackage{multirow}
\usepackage[table]{xcolor}
\usepackage{tikz}
\usepackage[most]{tcolorbox}
\usepackage{wrapfig}
\usepackage{subcaption}
\definecolor{cOurs}{HTML}{EDF9EF}

\title{CARTA: Composing and Preserving Relational Structure for Deep-Search Training}

\author{
  \textbf{Han Xu$^{*\dagger}$, Changwo Wu$^{*}$, Xiaojian Liu, Ke Xu,} \\
  \textbf{Xinran Chen, Jianqiang Xia, Yuchen Li} \\
  Baidu Inc. \\
  \texttt{xhbj66@gmail.com, wuchangwo@baidu.com}
}
\begin{document}
\maketitle
\begingroup
\renewcommand\thefootnote{}
\footnotetext{$^{*}$Equal contribution. $^{\dagger}$Corresponding author.}
\addtocounter{footnote}{-1}
\endgroup

\begin{abstract}
Training deep-search agents requires tasks that combine relational depth,
branching, and cross-path coupling. Longer chains alone need not provide
such composition, and the intended dependencies may be lost in generated
questions or left unaddressed in answer-correct teacher reasoning.
We call this discrepancy the \emph{relational fidelity gap}.
We introduce \textbf{CARTA} (\textbf{C}ompositional \textbf{A}nswer-\textbf{R}ooted \textbf{T}ask \textbf{A}ssembly),
an offline framework that explicitly composes relational structures and
preserves them in training data. Three graph operations construct
answer-rooted tasks, which are compiled into a reusable \emph{Relational
Contract} of relation obligations and entity bindings. The contract guides
question realization and revision, and selects teacher traces according to
their relation satisfaction. Under a shared teacher and supervised
fine-tuning protocol with matched example counts, CARTA outperforms
synthesis baselines across three benchmarks at two backbone scales.
Contract-guided realization raises whole-query conformance from $72.9\%$
to $86.3\%$; a separate comparison with source graphs held fixed yields
downstream gains of $4.1$--$6.6$ percentage points. On fixed tasks and
candidate pools, contract-based selection outperforms random and
evidence-only selection among answer-correct traces. These results support
composing relational dependencies and preserving them throughout
training-data construction. Code and data are available at
\url{https://github.com/tokencraft-lab/CARTA}.
\end{abstract}

\input{sections/introduction}
\input{sections/method}
\input{sections/experiment}
\input{sections/related_work}
\input{sections/conclusion}
\input{sections/limitations}

\bibliography{custom}

\clearpage
\appendix
\input{sections/appendix}

\end{document}

%% file: sections/introduction.tex
\section{Introduction}
\label{sec:intro}

Deep-search agents retrieve and integrate evidence distributed across the
open web. Training them requires questions that exercise the composition
of interdependent clues. These dependencies include chains of intermediate
entities (\emph{depth}), multiple constraints converging on one entity
(\emph{branching}), and cross-path relations connecting otherwise separate
dependencies (\emph{coupling}). Longer chains alone need not introduce
branching or coupling. Synthetic task construction should therefore make
these forms of relational composition explicit design choices.

\begin{figure}[t]
    \centering
    \includegraphics[width=\linewidth]{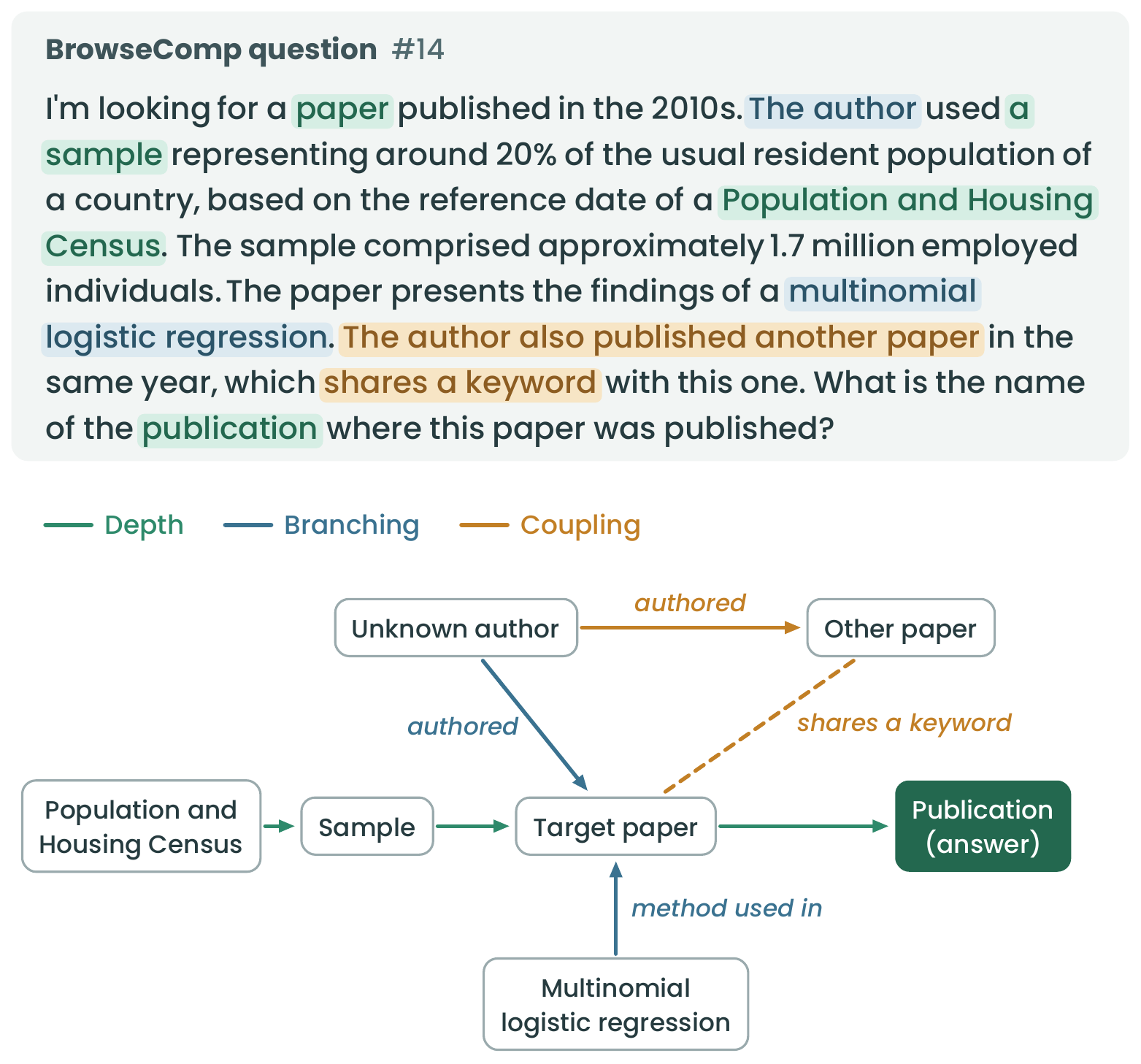}
    \caption{\textbf{Relational composition in a deep-search question.}
    The census, sample, target paper, and requested publication form a dependency chain (depth). Sample, authorship, and method constraints converge on the same target paper (branching). The dashed line links two papers by the same author through a shared keyword, closing a cycle in the underlying undirected graph (coupling). The graph shows selected constraints in the question.}
    \label{fig:constraint}
\end{figure}

Figure~\ref{fig:constraint} illustrates these relational patterns in a
BrowseComp question \citep{wei2025browsecompsimplechallengingbenchmark}.
The census, sample, target paper, and requested
publication form a dependency chain. Authorship, method, and sample
constraints converge on the target paper, while a shared-keyword relation
connects two papers linked through a common author, forming a cycle in the
underlying undirected graph. The same entities must be consistently
identified across these paths for the intended constraints to hold together.
These dependencies can be represented in a knowledge graph (KG), making
their composition explicit and linking each relation to supporting web
evidence.

Recent approaches control graph topology and evidence dispersion
\citep{chu2026redsearcherscalablecostefficientframework}, or adjust information
coverage and reasoning complexity through subgraph size
\citep{du2026openseekerdemocratizingfrontiersearch}.
WebShaper uses a set-theoretic formalization for layer-wise expansion and
approximate consistency checks \citep{tao2025webshaperagenticallydatasynthesizing}.
Other work targets shortcut risks during synthesis
\citep{deng2026fortsearchersynthesizingshortcutresistant} and separately checks
subgraph coverage and answer satisfaction
\citep{zhao2026lohosearchbenchmarkinglonghorizonsearch}.
Building on these advances, we examine how the dependencies chosen during
construction are reflected in the resulting training data.

Explicitly constructing relational structure does not ensure that it survives
question realization or teacher supervision. A generated question may omit
or alter a relation, or break a shared-entity binding across clauses, while
retaining a valid reference answer. An answer-correct teacher trace may
likewise leave intended relations unaddressed. We call the discrepancy
between the intended structure and its expression in questions and teacher
reasoning the \textbf{relational fidelity gap}. Answer correctness alone does
not reveal this gap. In an audit of 240 source graphs, a strong graph-to-query
baseline achieves $72.9\%$ whole-query structural conformance despite receiving
the complete relation inventory, shared entity identifiers, and explicit
preservation instructions.

Relational composition determines which dependencies training tasks contain;
relational fidelity concerns how fully those dependencies are reflected in
the resulting questions and teacher traces. This leads to two connected
questions: what relational structures should we synthesize for
deep-search training, and how can we faithfully carry them into questions
and teacher supervision?

We introduce \textbf{CARTA} (\textbf{C}ompositional \textbf{A}nswer-\textbf{R}ooted \textbf{T}ask \textbf{A}ssembly),
an offline framework for controlled relational composition and faithful
task and supervision construction. Three operations---\textsc{Extend},
\textsc{Branch}, and \textsc{Couple}---make depth, branching, and cross-path
coupling explicit construction choices in verified, answer-rooted graphs.
Each graph is then compiled into a \emph{Relational Contract}
of individually checkable relation obligations and entity bindings.
The contract guides question realization, localizes violations
for targeted revision, and scores relation satisfaction when selecting
among answer-correct teacher traces. The same specification thus connects
the structure we construct with the questions and supervision we retain.

We evaluate CARTA through supervised fine-tuning (SFT), first comparing
task corpora and then holding CARTA tasks fixed to compare trajectory
selection. Under a shared teacher and SFT protocol, CARTA outperforms
REDSearcher and OpenSeeker-v1 across BrowseComp
\citep{wei2025browsecompsimplechallengingbenchmark}, BrowseComp-ZH
\citep{zhou2025browsecompzhbenchmarkingwebbrowsing}, and
xbench-DeepSearch-2510 \citep{xbench2025xbench} at both 4B and 9B scales.
Operation ablations and
structure-mixture experiments show the training value of relational
composition. Contract-guided realization raises whole-query conformance
from $72.9\%$ to $86.3\%$; a separate paired-source-graph SFT comparison
shows accuracy gains of $4.1$--$6.6$ points over graph-to-query realization.
With tasks and answer-correct candidate traces fixed, contract-based
selection also outperforms random and evidence-only selection.
These results connect relational composition and fidelity to the
downstream value of the resulting training data.

Our contributions are threefold:
\begin{itemize}
    \item \textbf{Controllable relational composition.}
    We introduce a graph construction language that explicitly composes depth,
    branching, and coupling in answer-rooted task graphs, and characterize the
    graph family reachable through its three operations.

    \item \textbf{A shared contract for relational fidelity.}
    We compile each constructed graph into a Relational Contract of relation
    obligations and entity bindings, providing a common specification for
    question realization, targeted revision, and teacher-trajectory selection.

    \item \textbf{Empirical evidence for composition and fidelity.}
    Controlled SFT comparisons show the training value of relational
    composition. With source graphs held fixed, contract-guided realization
    yields more effective training data; with tasks and answer-correct
    candidate pools fixed, contract-based trajectory selection improves
    downstream performance.
\end{itemize}

%% file: sections/method.tex
\section{CARTA: Composing Relational Tasks and Supervision}
\label{sec:method}

CARTA makes two decisions explicit: which relational dependencies to compose
and how to preserve them in the training data. Starting from a candidate answer,
three operations build an evidence-supported graph under a structural request:
\textsc{Extend} lengthens a dependency path, \textsc{Branch} adds converging
constraints, and \textsc{Couple} connects existing paths. The graph is then
compiled into a \emph{Relational Contract}, which specifies the relations and
entity bindings to retain in the question and teacher reasoning. We use it
to audit and revise the question and to select a teacher trajectory for SFT.

\begin{figure*}[t]
    \centering
    \includegraphics[width=\textwidth]{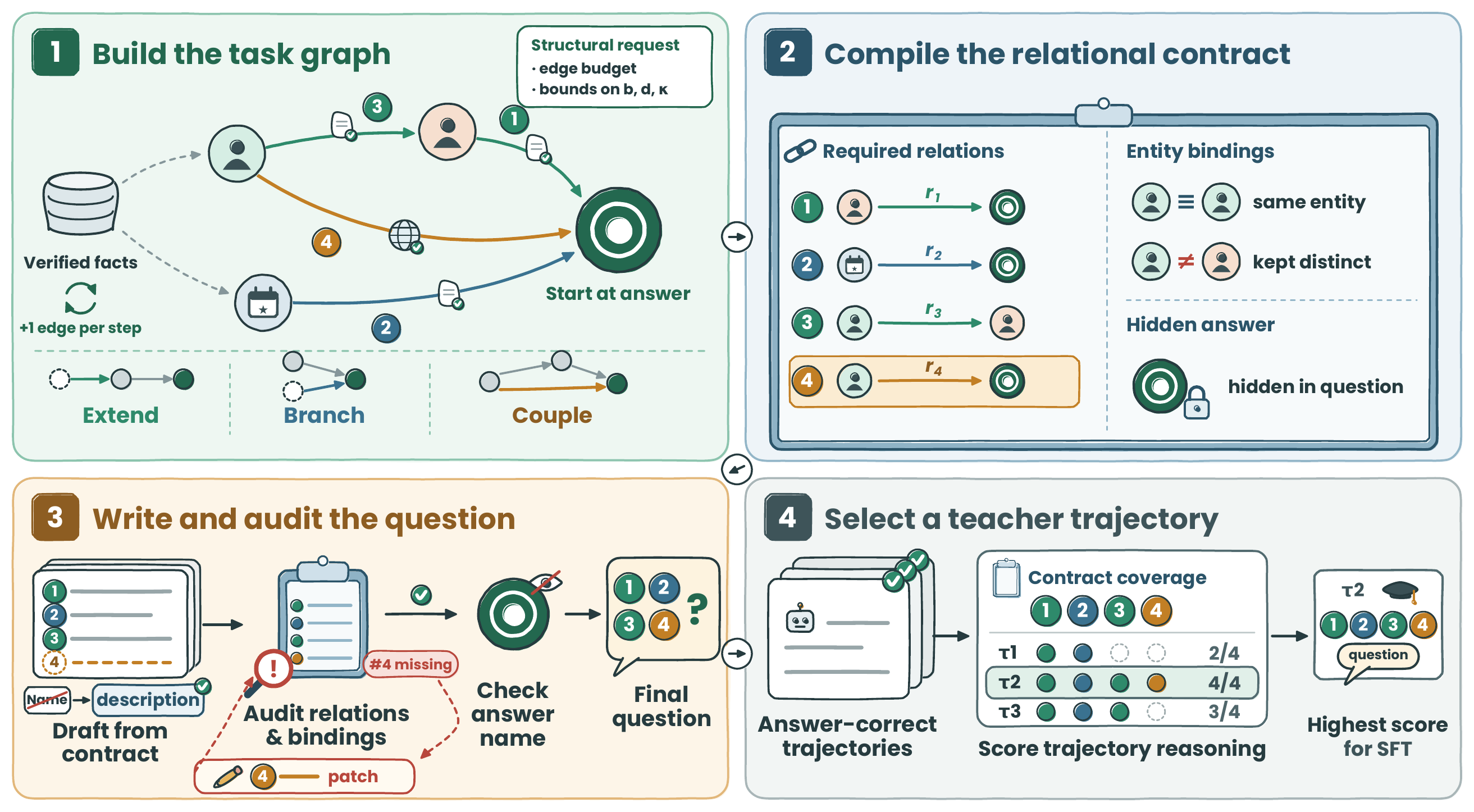}
    \caption{\textbf{Overview of CARTA.} (1)~Starting from a candidate answer, \textsc{Extend}, \textsc{Branch},
and \textsc{Couple} build an answer-rooted graph of verified relations.(2)~The graph is compiled into a relational contract $R_q=(E_q,\Pi_q,a)$.(3)~The question is realized with evidence-supported descriptions and audited against the contract; violations are repaired or the question is discarded.(4)~Among answer-correct teacher trajectories, the one whose reasoning covers the most obligations is selected for SFT; here only $\tau_2$ covers all four.}
    \label{fig:hero}
\end{figure*}

The contract provides a common reference for addressing the relational
fidelity gap at both stages. Query conformance checks what the question
expresses; trajectory scoring checks which obligations the teacher's
reasoning satisfies.

\paragraph{Notation.}
Construction starts from a Wikidata-based knowledge
graph~\citep{vrandecic2014wikidata}.
Relations selected for task construction are checked against source
pages, and additional relations discovered through web search are
incorporated after verification.
We denote the resulting graph of verified relations by $\mathcal{K}$.
A \emph{construction request} $\rho=(a;m,\beta^{-},\beta^{+})$ fixes a candidate answer
$a$, an edge budget $m$, and bounds $\beta^{-}\preceq\beta^{+}$ on the profile
$\phi(G)=(b,d,\kappa)$: peak in-degree $b$, longest relational path into the answer
$d$, and treewidth of the undirected projection $\kappa$.

\subsection{A Relational Graph Construction Language}
\label{sec:method-formal}

All graphs are answer-rooted: edges point \emph{toward} the answer, so every node
has a directed path to $a$ and $a$ itself has no outgoing edge. Construction
proceeds \emph{outward} from $a$, each step adding one edge $(w\!\to\!u)$ whose
target $u$ already belongs to the partial structure, so the structure stays
answer-connected throughout; graphs are simple, and we write $V$ for the current
node set and $\mathrm{indeg}(u)$ for the in-degree of $u$ within it. The coupling
coordinate $\kappa$ tracks cross-path coupling
\citep{chu2026redsearcherscalablecostefficientframework}.

\paragraph{Admissible structures.}
The upper bound
$\beta^{+}$ defines the admissible structure space
\begin{equation}
\begin{aligned}
\mathcal{H}_{\mathcal{K}}(\rho)=\{H:\;&H\text{ acyclic, }a\text{-rooted},\\
&H\hookrightarrow\mathcal{K},\ |E(H)|\le m,\\
&\phi(H)\preceq\beta^{+}\}
\end{aligned}
\label{eq:admissible-space}
\end{equation}
where $H\hookrightarrow\mathcal{K}$ means every entity and edge of $H$ belongs
to the verified relation supply. The budget $m$ limits the number of selected
relations. Peak in-degree, longest path, and treewidth are monotone under
subgraph inclusion, so construction can enforce the structural ceiling one
step at a time. Under exact profile checks, the admissible steps are
\begin{equation}
\begin{aligned}
\mathcal{A}(G,\rho)=\{\,(w\!\to\!u):\;&u\in V,\\
&(w\!\to\!u)\notin E(G),\\
&(w\!\to\!u)\in E(\mathcal{K}),\\
&G{+}(w\!\to\!u)\text{ acyclic},\\
&|E(G)|<m,\\
&\phi\bigl(G{+}(w\!\to\!u)\bigr)\preceq\beta^{+}\,\}.
\end{aligned}
\label{eq:admissible-steps}
\end{equation}
Every partial structure contained in an admissible target also satisfies
the exact upper bounds. The soft bound $\beta^{-}$ does not restrict
$\mathcal{A}$: it is the growth target of the step policy---bounding path length for
depth, steering operation choice for branching and coupling---so a step infeasible
in $\mathcal{K}$ leaves the realized profile $\widehat{\beta}=\phi(G)$ short of
$\beta^{-}$, reported as realized.

\paragraph{Construction primitives.}
Every step in $\mathcal{A}(G,\rho)$ is exactly one of three primitives
(Figure~\ref{fig:hero}, panel~1):
\begin{equation}
\begin{aligned}
\textsc{Extend}:&\ \ w\notin V,\ \ \mathrm{indeg}(u)=0,\\
\textsc{Branch}:&\ \ w\notin V,\ \ \mathrm{indeg}(u)\ge 1,\\
\textsc{Couple}:&\ \ w\in V\setminus\{a\},\ \ w\neq u,\\
&\ \ u\not\leadsto w,
\end{aligned}
\label{eq:operations}
\end{equation}
where $u\not\leadsto w$ means no directed path runs from $u$ to $w$. The three
\textsc{Couple} conditions preserve the answer's lack of an outgoing edge, the
absence of self-loops, and acyclicity; \textsc{Extend} and \textsc{Branch} need no
guard, since a new source cannot close a cycle. Each expands differently:
\textsc{Extend} lengthens a dependency path by one mediating relation; \textsc{Branch}
adds a converging predecessor that pins one entity, and away from the answer nests one
subproblem in another; \textsc{Couple} links two present entities, closing a cycle
that ties two separable paths through a bridge entity
\citep{yang-etal-2018-hotpotqa}---a reuse the contract later records as an identity
requirement (\S\ref{sec:method-specification}). It is also the only primitive that
can raise the coupling coordinate.

\begin{lemma}[Coupling arises exactly from \textsc{Couple}]
\label{lem:couple-kappa}
Let $G$ be built from $(\{a\},\emptyset)$ by the primitives of
Eq.~\eqref{eq:operations}, with $|E(G)|\ge 1$. Then $\kappa(G)\ge 2$ if and only
if at least one \textsc{Couple} step was applied; otherwise the undirected
projection of $G$ is a tree and $\kappa(G)=1$.
\end{lemma}

Appendix~\ref{sec:app-worked-example} carries one task through construction, its
contract, and realization; the proof is in \S\ref{sec:app-treewidth}.

\paragraph{Reachability.}
For a fixed verified relation supply $\mathcal{K}$, let
$\mathcal{C}_{\mathcal{K}}(\rho)$ be the structures reachable from $a$ by the
three operations using the exact admissible steps of
Eq.~\eqref{eq:admissible-steps}. Admissibility gives
$\mathcal{C}_{\mathcal{K}}(\rho)\subseteq\mathcal{H}_{\mathcal{K}}(\rho)$; the
reverse is constructive.

\begin{proposition}[Reachability of the construction language]
\label{prop:reachability}
Let $H$ be answer-rooted and acyclic with $H\hookrightarrow\mathcal{K}$,
$|E(H)|\le m$, and $\phi(H)\preceq\beta^{+}$. Then $H$ is reachable from $a$ by
the three construction primitives.
\end{proposition}

Thus $\mathcal{C}_{\mathcal{K}}(\rho)=\mathcal{H}_{\mathcal{K}}(\rho)$:
the three operations are constructively complete for the admissible graph
space under exact profile checks (proof in \S\ref{sec:app-treewidth}).
In practice, a treewidth upper bound keeps construction within the ceiling,
at the cost of possibly rejecting feasible steps. Here
$\mathcal{K}=\mathcal{K}_0\cup E_{\mathrm{confirmed}}$ includes the verified
edges added through evidence discovery (\S\ref{sec:method-realize}).

\subsection{The Relational Contract}
\label{sec:method-specification}

The constructed graph fixes the intended task structure. Its
\emph{Relational Contract} exposes that structure as requirements shared by
question realization and teacher-trajectory selection:
\begin{equation}
R_q=(E_{q},\Pi_{q},a),
\label{eq:relational-task}
\end{equation}
Here $E_{q}=\{(h,r,t)\}$ collects the
entity--relation--entity obligations the query must express, each a verified,
individually checkable graph unit; shared-attribute obligations are symmetric and
carry no direction. $\Pi_{q}=({\sim},{\neq})$
pairs a coreference relation over mentions with a distinctness relation over
entities, fixing which mentions denote one entity and which entities stay apart.
The answer $a$ is inherited from $G$ and withheld from the question.
Together, the obligations and bindings retain the graph's dependency paths,
converging constraints, and shared entities.
For example, in Appendix~\ref{sec:app-worked-example}, David Alegre
participates in both a sibling relation and a playing-origin relation.
The contract binds the two references to the same person, preserving the
connection between these paths.

\paragraph{Conformance.}
A query \emph{conforms} to $R_q$ when it preserves every recorded requirement:
\begin{equation}
\begin{aligned}
q \models R_q \iff &\bigwedge_{e \in E_q} \bigl(\mathrm{expr}(q, e) \wedge \mathrm{rel}(q, e) \wedge \mathrm{dir}(q, e)\bigr) \\
&\wedge \mathrm{noadd}(q, E_q) \wedge \mathrm{bind}(q, \Pi_q).
\end{aligned}
\end{equation}
$\mathrm{expr}(q,e)$ holds when $q$ asserts obligation $e$ between the entities it
names; $\mathrm{rel}(q,e)$ and $\mathrm{dir}(q,e)$ when its
relation and semantic direction match $e$, with licensed converses equivalent and
$\mathrm{dir}\equiv\top$ for symmetric obligations;
$\mathrm{noadd}(q,E_q)$ when $q$ adds no relation between the task entities
beyond $E_q$; $\mathrm{bind}(q,\Pi_q)$ when $q$ realizes every required
coreference as one entity and keeps required-distinct entities apart.
We check answer hiding separately during synthesis
(\S\ref{sec:method-realize}).

\subsection{Contract-Guided Synthesis}
\label{sec:method-realize}

The synthesis procedure first builds a graph under $\rho$ and compiles its
contract. It then generates and revises the question against that fixed
specification, checking that the composed dependencies survive realization.

\paragraph{Constructing under the request.}
Construction starts from $G=(\{a\},\emptyset)$ and repeatedly draws a step from
$\mathcal{A}(G,\rho)$ (Eq.~\eqref{eq:admissible-steps}) under a staged
\textsc{Select} policy, until a stopping condition or exhaustion.
The full loop is in Appendix~\ref{sec:app-construction}.
\textsc{Couple} requires a relation between two existing entities
(Eq.~\eqref{eq:operations}), which the verified graph may lack. CARTA then
proposes entity pairs and searches the web for a relation connecting them.
Relations confirmed by retrieved evidence join $E_{\mathrm{confirmed}}$;
Appendix~\ref{sec:app-coupling-supply} covers tool routing, confirmation, shared
attributes, and per-graph limits.

\paragraph{Realizing the contract.}
Realization translates the contract into a natural-language question in three
steps (a worked example appears in Appendix~\ref{sec:app-worked-example}).
First, direct entity cues---which can expose the answer or permit
single-name lookup \citep{deng2026fortsearchersynthesizingshortcutresistant}---give
way to evidence-supported descriptions, aliases, typed referring expressions, or
symbolic handles, as in prior deep-search synthesis
\citep{tongyideepresearchteam2026tongyideepresearchtechnicalreport,lu2025deepdiveadvancingdeepsearch}.
These licensed descriptions provide referring expressions for the graph
entities; $E_q$ specifies the relations to express between them. Substitution
preserves the entity assigned to each relation endpoint and introduces no
additional relation between task entities. The realizer receives the licensed
descriptions in place of the non-answer entity names. Then each
obligation is lowered into its own clause, head and tail in subject and object
position for directed ones (\S\ref{sec:app-plan-rules}). Finally, a fluency pass
folds the planned claims into prose without touching the rubric they must satisfy.

\paragraph{Auditing against the contract.}
A model-based judge, $\mathrm{Check}(q,R_q)$, evaluates the criteria in
Eq.~\eqref{eq:rubric-satisfaction-expanded} and returns a set of violations
$\Delta$, each linked to an obligation or entity binding. Revision edits
the affected claims and submits the question for another audit. Questions
with remaining violations are discarded. A deterministic surface check
also verifies that no withheld name appears in $q$.

The resulting question is paired with its graph and contract. We next use
that contract to select the teacher trajectory attached to the training task.

\subsection{Contract-Based Supervision Selection}
\label{sec:method-selection}

The realized question and its teacher trace should reflect the same
relational requirements. For each task $q$, a shared teacher produces a set of trajectories
$\mathcal{T}_q$. We first keep the trajectories whose final answers match the
reference answer. Among this answer-correct pool, CARTA scores a trajectory by
the fraction of contract obligations covered in its reasoning:
\begin{equation}
s(\tau,R_q)=
\frac{\sum_{e\in E_q}\mathbf{1}\{\mathrm{cover}(\tau,e\mid R_q)\}}
{|E_q|},
\label{eq:trajectory-contract-score}
\end{equation}
Here $\mathrm{cover}(\tau,e\mid R_q)$ holds when the reasoning satisfies
the complete entity--relation--entity obligation, using the correct endpoints
and relation and consistent entity bindings under $\Pi_q$. Mentioning the
entity names or relation keywords alone is insufficient.
We select the highest-scoring trajectory for SFT. In the experiments,
random selection draws from the same answer-correct pool. We assess
retrieved-evidence support separately.

%% file: sections/experiment.tex
\section{Experiments}
\label{sec:experiments}
We test whether composing relational dependencies and preserving them in
training data improves deep-search performance. We first compare CARTA
tasks with REDSearcher and OpenSeeker-v1, then examine relational
composition and question realization (\S\ref{sec:exp-synthesis}).
We next hold CARTA tasks fixed to evaluate trajectory selection
(\S\ref{sec:exp-selection}). To examine the relational fidelity gap,
we measure question conformance and reasoning satisfaction in the
corresponding experiments.
Additional audits assess answerability and factual support
(\S\ref{sec:exp-audits}).

\subsection{Experimental Setup}
\label{sec:exp-setup}

\textbf{Task-synthesis comparison.} We compare SFT on 5,000 tasks from
REDSearcher, OpenSeeker-v1, and CARTA at two backbone sizes, Qwen3.5-9B
and Qwen3.5-4B \citep{qwen3.5}. We regenerate teacher trajectories for all
three corpora with DeepSeek-V4-Pro~\citep{deepseekai2026deepseekv4}, using the
same tools and decoding settings, and retain answer-correct trajectories.
Within each backbone block, training starts from the same checkpoint and
uses the same implementation and optimization recipe
(\S\ref{sec:app-training}). The comparison varies the task corpus while
fixing the teacher, example count, and training procedure.

\textbf{Trajectory-selection comparison.} This experiment uses a separate set of 3,000 CARTA
tasks. It holds the tasks and candidate trajectories fixed and varies
which trajectory is retained for each task
(\S\ref{sec:exp-selection}).

CARTA retains the graph, contract, and final query for each task.
Construction controls and the post-generation benchmark-overlap audit
are described in Appendix~\ref{sec:app-difficulty}.

\textbf{Evaluation.} We evaluate BrowseComp
\citep{wei2025browsecompsimplechallengingbenchmark}, BrowseComp-ZH
\citep{zhou2025browsecompzhbenchmarkingwebbrowsing}, and
xbench-DeepSearch-2510 \citep{xbench2025xbench} through a shared deep-search
harness with fixed tools, decoding, turn and rollout budgets, judge, and
benchmark snapshot. We report three evaluation runs per trained checkpoint
and one checkpoint per condition; the means capture decoding and execution
variability.

\subsection{Evaluating Task Synthesis}
\label{sec:exp-synthesis}

We first measure the downstream value of CARTA tasks, then examine two
design choices: composing relational dependencies and preserving them
when writing the questions.

\subsubsection{Comparison with Other Synthesis Methods}
\label{sec:exp-utility}

\begin{table*}[t]
  \centering
  \small
  \renewcommand{\arraystretch}{1.15}
  \begin{tabularx}{\textwidth}{>{\raggedright\arraybackslash}p{0.24\textwidth} c *{3}{>{\centering\arraybackslash}X}}
    \toprule
    \textbf{Model } & \textbf{Training} & \textbf{BrowseComp} & \textbf{BC-ZH} & \textbf{xbench-2510} \\
    \midrule
    \rowcolor{gray!10} \multicolumn{5}{c}{\textit{Controlled comparison (matched size and examples): Qwen3.5-9B}} \\
    \midrule
    No SFT (base) & - & 26.6 & 35.9 & 31.7 \\
    REDSearcher & SFT & 40.9 & 54.3 & 43.3 \\
    OpenSeeker-v1 & SFT & 44.3 & 54.7 & 50.0 \\
    \rowcolor{cOurs}
    CARTA & SFT & \textbf{52.4} & \textbf{57.0} & \textbf{56.0} \\
    \midrule
    \rowcolor{gray!10} \multicolumn{5}{c}{\textit{Controlled comparison (matched size and examples): Qwen3.5-4B}} \\
    \midrule
    No SFT (base) & - & 16.9 & 33.6 & 30.3 \\
    REDSearcher & SFT & 37.7 & 47.8 & 44.0 \\
    OpenSeeker-v1 & SFT & 39.7 & 46.4 & 48.0 \\
    \rowcolor{cOurs}
    CARTA & SFT & \textbf{46.6} & \textbf{48.4} & \textbf{54.0} \\
    \bottomrule
  \end{tabularx}
  \caption{\textbf{Main results on deep-search benchmarks.} Within each block,
  SFT rows use 5k examples from the indicated corpus and share the
  \S\ref{sec:exp-setup} protocol (details in \S\ref{sec:app-training}), and
  scores are three-run means (``-'': not applicable).}
  \label{tab:main-results}
\end{table*}

Training on CARTA gives the highest accuracy in every benchmark and backbone
block (Table~\ref{tab:main-results}). At 9B, gains over the strongest
comparison corpus for each benchmark are $8.1/2.3/6.0$ points; at 4B,
they are $6.9/0.6/6.0$. The advantage is largest on BrowseComp and
smaller on BC-ZH at both scales. The consistent gains across the two
backbones motivate a closer look at the tasks: which relational structures
contribute to training, and how well are they preserved in the questions?
Per-corpus teacher search statistics are in
Appendix~\ref{sec:app-supervision-controls}.

\subsubsection{Relational Composition}
\label{sec:exp-attribution}

Branching brings multiple constraints onto a shared entity, while coupling
connects paths already present in the graph. We examine their training
contribution, their role in constraining answers, and the value of mixing
composition levels. Table~\ref{tab:ablation}A reports the operation ablation.

\paragraph{Branching and coupling contribute differently.}
We begin with \textsc{Extend}-only chains and separately enable
\textsc{Branch}, \textsc{Couple}, or both, generating 3,000 training examples
per condition for Qwen3.5-9B.
Branching improves all three benchmarks. Coupling gives larger gains than
Branching on BrowseComp and xbench, but reduces accuracy on BC-ZH.
Using both operations gives the strongest results on all three benchmarks,
exceeding Chain by $4.8/3.9/3.7$ points. Their different benchmark profiles,
together with the gains from using both, favor a construction language
that includes both converging constraints and cross-path connections.

\paragraph{The added relations constrain the answer space.}
To examine whether the added relations participate in identifying the
answer, we remove a branching or coupling clause from an accepted question.
Removing these clauses
increases alternative-answer discovery by 11.3 and 6.7 points under the
same solver budget. These relations therefore help disambiguate the
answer in the realized questions, connecting the graph operations to the
constraints a solver must resolve. Settings and deletion results are in
Appendices~\ref{sec:app-operation-ablation}
and~\ref{sec:app-relation-necessity}.

\paragraph{Mixing composition levels improves training.}
\label{sec:exp-structure}
Under matched supervision quantities, an equal mixture of low- and
high-structure tasks outperforms either subset alone on all three benchmarks.
The mixture exceeds the high-structure subset by $2.1/2.3/2.0$ points:
the best training corpus combines composition levels. Together with the
operation ablation, this favors diversity in relational structure.
The full comparison is in
Appendix~\ref{sec:app-structural-diversity}.

\begin{table*}[t]
  \centering
  \small
  \renewcommand{\arraystretch}{1.15}
  \begin{tabularx}{\textwidth}{>{\raggedright\arraybackslash}p{0.19\textwidth} >{\raggedright\arraybackslash}p{0.19\textwidth} *{3}{>{\centering\arraybackslash}X}}
    \toprule
    \textbf{Ablation} & \textbf{Variant} & \textbf{BrowseComp} & \textbf{BC-ZH} & \textbf{xbench-2510} \\
    \midrule
    \multirow{4}{=}{A. Construction operations (3,000)}
      & Chain     & 41.9 & 51.6 & 44.6 \\
      & Branching & 43.4 & 53.6 & 45.0 \\
      & Coupling  & 44.6 & 50.1 & 46.0 \\
      & All CARTA & \textbf{46.7} & \textbf{55.5} & \textbf{48.3} \\
    \midrule
    \multirow{2}{=}{B. Realization (3,000 pairs)}
      & graph-to-query  & 40.6 & 51.4 & 41.7 \\
      & full CARTA & \textbf{46.7} & \textbf{55.5} & \textbf{48.3} \\
    \midrule
    \multirow{3}{=}{C. Rollout selection (3,000)}
      & random correct  & 48.0 & 55.9 & 47.3 \\
      & Evidence-only   & 50.6 & 58.4 & 50.0 \\
      & Contract-selected & \textbf{52.3} & \textbf{60.0} & \textbf{52.3} \\
    \bottomrule
  \end{tabularx}
\caption{Controlled comparisons of task synthesis
(A: construction; B: realization) and trajectory selection on fixed CARTA
tasks (C). Accuracy (\%), three-run
means, Qwen3.5-9B. Each group uses its own controlled cohort; comparisons
are within groups.}
  \label{tab:ablation}
\end{table*}

\subsubsection{Contract-Guided Realization}
\label{sec:exp-trust}

The composition experiments show the value of deliberately choosing
relational dependencies. We next examine how faithfully questions express
those dependencies. We measure relation and binding preservation, test
targeted revision, and compare downstream training on questions realized
from the same source graphs.

\paragraph{Explicit bindings preserve relational composition.}
We realize each of 240 source graphs under three conditions that share
the relation inventory and licensed descriptions but differ in how they
use the contract. All use GPT-5.2 and a matched planning-and-revision
budget. GPT-4o judges every output before acceptance.
Table~\ref{tab:realization-summary} summarizes the main comparison;
the five-condition evaluation and full error breakdown are in
Appendix~\ref{sec:app-realization}.

\begin{table}[t]
\centering\small
\renewcommand{\arraystretch}{1.12}
\begin{tabularx}{\columnwidth}{@{}>{\raggedright\arraybackslash}Xrr@{}}
\toprule
Condition & Recall & Conf. \\
\midrule
Strong graph-to-query & 87.2 & 72.9 \\
CARTA w/o explicit bindings & 89.8 & 77.1 \\
Full CARTA & \textbf{93.5} & \textbf{86.3} \\
\bottomrule
\end{tabularx}
\caption{Realization fidelity (\%) on 240 paired source graphs.
Recall is query-macro relation recall; Conf.\ is whole-query structural
conformance under the automated audit. Full metrics and the addition-check
protocol are in Table~\ref{tab:realization} and
Appendix~\ref{sec:app-realization}.}
\label{tab:realization-summary}
\end{table}

Providing the graph inventory and preservation instructions yields 72.9\%
conformance; full CARTA reaches 86.3\%. Adding explicit bindings raises
relation recall from 89.8\% to 93.5\% and whole-query conformance from
77.1\% to 86.3\%. Identity splits fall from 8.3\% to 3.5\%, and merges
from 5.2\% to 2.1\%. Explicit bindings help the realizer express relations
through the same intended entities, preserving the connections that make
them a composed task.

\paragraph{Localized feedback improves revision.}
Starting from identical initial questions and holding the contract fixed,
localized feedback raises conformance from 79.17\% to 85.83\% compared with
generic contract feedback, with fewer relation and identity-binding errors
(Appendix~\ref{sec:app-revision}). Providing the contract makes the
requirements available; locating violations in particular obligations
helps the realizer repair them. Cross-family judges and human calibration
support the fidelity comparison (Appendix~\ref{sec:app-humancheck}).

\paragraph{Realization affects downstream training.}
\label{sec:exp-realization}
To connect question realization to training utility, we generate strong
graph-to-query and full-CARTA questions from the same 3,000 source graphs.
We regenerate trajectories with the same teacher, tools, and correctness
filter, then use the same SFT recipe with supervised tokens matched within
1\%. Full CARTA improves accuracy by $6.1/4.1/6.6$ points
(Table~\ref{tab:ablation}B). With the source graphs held fixed,
contract-guided realization produces more effective training data.
Together with the fidelity results, this shows the value of preserving
the constructed dependencies when writing the training questions.
The paired-data setup is in Appendix~\ref{sec:app-realization}.

\subsection{Evaluating Trajectory Selection}
\label{sec:exp-selection}
Once a question has been realized, its contract also provides a criterion
for choosing the teacher trace used for training. We hold the CARTA tasks
and answer-correct candidate pool fixed to compare Random, Evidence-only,
and Contract-selected. The contract scores whether a trace satisfies the
relations required by the question.

\paragraph{Relational fidelity distinguishes answer-correct traces.}
For each of 3,000 tasks, we sample five teacher rollouts and choose one
from the answer-correct pool using Random, Evidence-only, or
Contract-selected. The task, candidate pool, and SFT recipe are fixed.
Contract-selected improves accuracy over Random by $4.3/4.1/5.0$ points
and Evidence-only by $1.7/1.6/2.3$ points
(Table~\ref{tab:ablation}C). Even among traces that reach the correct
answer, selecting for satisfaction of the task's relations improves
the resulting supervision.

\paragraph{Evidence support and training utility rank differently.}
Evidence-only achieves higher retrieved-evidence support than
Contract-selected (91.3\% versus 88.0\%), while Contract-selected has
higher reasoning satisfaction (97.6\% versus 94.1\%) and downstream
accuracy on all three benchmarks. The two selectors favor different
properties: retrieving support for the relations and satisfying them in
the reasoning. The downstream results favor selecting traces that
complete these relational obligations with consistent entity bindings.
Full reasoning/evidence metrics and the comparison controlling tool-call
counts are in Appendix~\ref{sec:app-trajectory-selection}.

\subsection{Additional Data Audits}
\label{sec:exp-audits}
Structural conformance measures preservation of the selected graph;
we separately check the answers and the facts used to construct it.
An independent solver supports the reference answer on 95.0\% of sampled
tasks. Re-retrieval for factual verification finds 2.01\% of textual
construction units unsupported, or 4.41\% when unresolved cases count as
errors. The full audits, including answer exposure, are in
Appendices~\ref{sec:app-audits} and~\ref{sec:app-factaudit}.
Supplementary analyses compare observed structural coverage with WebShaper
and report synthesis costs
(Appendices~\ref{sec:app-webshaper} and~\ref{sec:app-cost}).

%% file: sections/related_work.tex
\section{Related Work}
\label{sec:related}

\subsection{Search Agents and Training Data}
\label{sec:related-agents}

Search agents combine reasoning with retrieval
\citep{yao2023reactsynergizingreasoningacting,li2025searcho1agenticsearchenhanced}
and learn search behavior through imitation, human feedback, and reinforcement
learning
\citep{nakano2022webgptbrowserassistedquestionansweringhuman,jin2025searchr1trainingllmsreason,song2025r1searcherincentivizingsearchcapability,zheng2025deepresearcherscalingdeepresearch}.
Training data can be built by generating trajectories for existing
question-answer pairs \citep{sun-etal-2025-simpledeepsearcher}, or by
synthesizing new tasks and their trajectories
\citep{wu2025webdancerautonomousinformationseeking,Li2025WebSailorNS,li2025websailorv2bridgingchasmproprietary,liu2025webexplorerexploreevolvetraining,du2026openseekerdemocratizingfrontiersearch,du2026openseekerv2pushinglimitssearch,tongyideepresearchteam2026tongyideepresearchtechnicalreport}.

\subsection{Structured Task Synthesis and Supervision}
\label{sec:related-structure}

REDSearcher controls graph topology and evidence dispersion
\citep{chu2026redsearcherscalablecostefficientframework}, while OpenSeeker
adjusts information coverage and reasoning complexity through subgraph size
\citep{du2026openseekerdemocratizingfrontiersearch,du2026openseekerv2pushinglimitssearch}.
DeepDive varies walk length \citep{lu2025deepdiveadvancingdeepsearch}, and
WebShaper formalizes layer-wise expansion and consistency validation
\citep{tao2025webshaperagenticallydatasynthesizing}.
Complementary work examines compositional dependence and shortcut resistance
\citep{trivedi-etal-2022-musique,deng2026fortsearchersynthesizingshortcutresistant},
targets difficulty with solver feedback \citep{xu-etal-2026-sage}, and
checks subgraph coverage separately from answer satisfaction
\citep{zhao2026lohosearchbenchmarkinglonghorizonsearch}.

For supervision, QUEST uses query-specific rubric trees to evaluate responses,
filter SFT trajectories, and provide RL rewards
\citep{xie2026questtrainingfrontierdeep}.
CARTA derives a shared contract of relation obligations and entity bindings
from the task graph to guide both question realization and teacher-trajectory
selection.

%% file: sections/conclusion.tex
\section{Conclusion}
\label{sec:conclusion}

We presented CARTA, an offline framework that addresses two connected
questions: which relational dependencies to synthesize for deep-search
training, and how to preserve them in questions and teacher supervision.
Three graph operations compose depth, branching, and coupling; a shared
Relational Contract carries the resulting requirements into realization
and trajectory selection. CARTA data outperforms synthesis baselines across
three benchmarks and two backbone scales. Controlled experiments support
the value of combining branching and coupling and mixing composition levels.
They also show that contract-guided realization produces more effective
training data from the same source graphs, and that relation satisfaction
helps select useful supervision among answer-correct traces. These findings
highlight the joint value of designing relational composition and preserving
the resulting dependencies throughout training-data construction.

%% file: sections/limitations.tex
\section*{Limitations}

Our training experiments use Qwen3.5 models at two scales, 4B and 9B.
Evaluating CARTA with other model families and larger backbones would help
assess how its benefits generalize. We focus on search tasks with known
answers and explicit relational constraints; extending the framework to
open-ended research tasks remains future work.

%% file: sections/appendix.tex
\section{Training Setup}
\label{sec:appendix}

The appendix gives training settings (\S\ref{sec:appendix}), construction
and realization details (\S\ref{sec:app-generation}), additional experiments
and audits (\S\ref{sec:app-evaluation}), and prompt templates and cases
(\S\ref{sec:app-prompts-cases}).

\subsection{Training and Rollout Setup}
\label{sec:app-training}

\paragraph{Supervised fine-tuning.} The controlled SFT runs use the VERL
training framework with the same Qwen3.5-9B initialization (Qwen3.5-4B for the
smaller block), data format, optimizer, and evaluation interface for all
training conditions. The main corpus comparison uses 5k examples per condition;
the controlled studies specify their sample sizes in the corresponding sections.
We fine-tune for 3 epochs with a maximum sequence length of $262{,}144$ ($256\times1024$)
tokens, with sequence packing to improve long-context utilization. Training uses
bf16 precision and the Adam optimizer with $\beta_1=0.9$, $\beta_2=0.95$,
$\epsilon=10^{-8}$, weight decay $0.01$, and
gradient clipping at $1.0$. We use a cosine learning-rate schedule with peak
learning rate $2\times10^{-5}$, minimum learning rate $10^{-7}$, and $2$ warmup
iterations. We mask observation (tool-response) tokens from the SFT loss, so the
model is trained only on its own reasoning and actions and not on returned
evidence. We report sample count as the primary training unit and token count
as a supplementary corpus statistic.

\paragraph{Trajectory rollout.} We construct training trajectories in the ReAct
format \citep{yao2023reactsynergizingreasoningacting}, in which a shared
DeepSeek-V4-Pro teacher solves each synthesized task over multiple
turns. At each step the agent emits a free-form \emph{Thought} (unrestricted
natural-language reasoning for planning and decomposition), takes an
\emph{Action} and, for tool calls, receives the returned \emph{Observation}
before choosing the next move. Available capabilities include web search and
page retrieval \citep{serper,jina}, Google Maps, Google Scholar, and Python
execution; these capabilities are available during rollout as well as during
entity-cue obfuscation. \textsc{Answer} commits the final response. Rollouts are executed over query
arrays in parallel and each is capped at 100 turns. We keep only trajectories
whose final answer matches the reference before SFT (\S\ref{sec:exp-setup}).

\begin{table*}[t]
  \centering
  \small
  \renewcommand{\arraystretch}{1.15}
  \begin{tabularx}{\textwidth}{>{\raggedright\arraybackslash}p{0.30\textwidth} c *{3}{>{\centering\arraybackslash}X}}
    \toprule
    \textbf{Model / system} & \textbf{Training} & \textbf{BrowseComp} & \textbf{BC-ZH} & \textbf{xbench-2510} \\
    \midrule
    \rowcolor{gray!10} \multicolumn{5}{c}{\textit{Proprietary agents (published reference)}} \\
    \midrule
    Claude-4.5-Sonnet & - & 24.1 & 42.4 & - \\
    Gemini-3-Pro & - & 37.8 & 66.8 & - \\
    OpenAI-o3 & - & 49.1 & 68.7 & - \\
    GPT-5-High & - & 54.9 & 63.0 & - \\
    \midrule
    \rowcolor{gray!10} \multicolumn{5}{c}{\textit{Large-scale open-source agents (published reference, $\approx$30B)}} \\
    \midrule
    WebSailor-V2-30B-SFT & SFT & 24.4 & 28.3 & - \\
    WebSailor-V2-30B-RL & SFT+RL & 35.3 & 44.1 & - \\
    WebLeaper-30B-SFT & SFT & 27.7 & - & - \\
    Tongyi DeepResearch-30B & CPT+SFT+RL & 43.4 & 46.7 & 55.0 \\
    REDSearcher-30B & CPT+SFT+RL & 42.1 & 49.8 & - \\
    OpenSeeker-v1-30B-SFT & SFT & 29.5 & 48.4 & - \\
    OpenSeeker-v2-30B-SFT & SFT & 46.0 & 58.1 & - \\
    \bottomrule
  \end{tabularx}
  \caption{\textbf{Contextual positioning for Table~\ref{tab:main-results}.}
  Published proprietary and large-scale ($\approx$30B) open-source agents,
  reproduced from the respective technical reports and public benchmark
  tables~\citep{Li2025WebSailorNS,li2025websailorv2bridgingchasmproprietary,tao2025webleaperempoweringefficiencyefficacy,du2026openseekerdemocratizingfrontiersearch,du2026openseekerv2pushinglimitssearch,tongyideepresearchteam2026tongyideepresearchtechnicalreport,chu2026redsearcherscalablecostefficientframework}.
  These tiers are contextual only: they start from different base checkpoints, are
  not run under our protocol, and where reported their training sets are larger than
  ours (15k WebLeaper; 11.7k/10.6k OpenSeeker-v1/v2). ``-'' denotes not reported or
  not applicable.}
  \label{tab:main-context}
\end{table*}

\subsection{Supervision Selection}
\label{sec:app-selection}

For each task, the shared teacher produces multiple ReAct trajectories. We
discard trajectories whose final answers do not match the reference. Random
selection samples one trajectory from the remaining pool. Contract-selected
chooses the trajectory with the largest fraction of complete relation
obligations satisfied with consistent entity bindings, as defined in
Eq.~\eqref{eq:trajectory-contract-score}. Evidence-only selects the trajectory
with the largest fraction of obligations supported by retrieved evidence.
All three rules use the
same answer-correct pool and retain one trajectory per task for SFT.

\section{Construction and Realization}
\label{sec:app-generation}

\subsection{Construction Loop}
\label{sec:app-construction}

We use GPT-5.2 for relation verification and question realization.
Algorithm~\ref{alg:construction} states the loop summarized in
\S\ref{sec:method-realize}. A step is identified with the single edge it adds, and
$\mathcal{S}$ collects the steps that are admissible at the current partial
structure: their source and target match one case of Eq.~\eqref{eq:operations},
their edge is supported by $\mathcal{K}$, and the resulting structure still
satisfies Eq.~\eqref{eq:admissible-space}. \textsc{Select} is the only component
the operations and bounds leave free; it weights the candidate steps by the
coordinatewise shortfall of $\phi(G)$ against the soft target $\beta^{-}$, so it
determines which structures are produced often, not which are reachable
(\S\ref{sec:method-formal}), and the same holds when the policy additionally
targets positional properties such as recurring branching.

\begin{algorithm}[t]
\caption{Answer-outward construction}
\label{alg:construction}
\begin{algorithmic}[1]
\Require knowledge graph $\mathcal{K}$
\Statex \hspace{\algorithmicindent}request $\rho=(a;m,\beta^{-},\beta^{+})$
\Ensure graph $G$; realized profile $\widehat{\beta}$
\State $G\gets(\{a\},\emptyset)$
\Repeat
  \State $\mathcal{S}\gets$ admissible steps at $G$
  \If{$\mathcal{S}=\emptyset$}
    \State \textbf{break}
  \EndIf
  \State $s\gets\textsc{Select}(\mathcal{S},\beta^{-},\phi(G))$
  \State $G\gets G+s$
\Until{the policy elects to stop}
\State $\widehat{\beta}\gets\phi(G)$
\State \Return $G,\ \widehat{\beta}$
\end{algorithmic}
\end{algorithm}

\subsection{A Worked Example}
\label{sec:app-worked-example}

We thread one small task through the three stages---construction, contract, and
realization---to make the definitions of \S\ref{sec:method} concrete on a single
running structure. The structure is deliberately small enough to verify by eye
and to exhibit all four realization failures; \S\ref{sec:app-case} shows items
taken from the reported runs instead. The answer is the field-hockey club
\emph{Club Egara}; it is withheld in the emitted query and referred to as the
target throughout.

\paragraph{Construction.}
Starting from the answer, construction selects four evidence-supported edges, all
pointing toward the answer $\mathrm{Ans}$:
\begin{equation}
\begin{aligned}
R&\!\to\!\mathrm{Ans}\\[-2pt]
&\quad(\text{Ram\'on Alegre played for}),\\
C&\!\to\!\mathrm{Ans}\\[-2pt]
&\quad(\text{2018--19 Divisi\'on de Honor won by}),\\
D&\!\to\!R\\[-2pt]
&\quad(\text{David Alegre is the brother of}),\\
D&\!\to\!\mathrm{Ans}\\[-2pt]
&\quad(\text{David Alegre started playing at}).
\end{aligned}
\label{eq:running-example}
\end{equation}
Two steps attach Ram\'on and the 2018--19 Divisi\'on de Honor as converging
predecessors of the answer, and $D\!\to\!R$ adds David as a predecessor of
Ram\'on. The final edge $D\!\to\!\mathrm{Ans}$ is a \textsc{Couple} step: both
endpoints are already present, so it closes the undirected triangle
$D\text{--}R\text{--}\mathrm{Ans}$ and ties the sibling path to David's own path
into the club. The resulting profile is $\phi(G)=(3,2,2)$---peak in-degree three
at the answer, longest path $D\!\to\!R\!\to\!\mathrm{Ans}$ of length two, and
treewidth two from the single \textsc{Couple} step
(Lemma~\ref{lem:couple-kappa}).

\paragraph{The contract.}
Compiling $G$ gives $R_q=(E_q,\Pi_q,a)$. $E_q$ lists the four obligations of
Eq.~\eqref{eq:running-example}, each a separately checkable claim. $\Pi_q$ records
that \emph{David Alegre} denotes one person across the sibling and origin
obligations, that the answer denotes one club across the three obligations that
reach it, and that the answer's predecessors---Ram\'on, the competition, and
David---remain distinct. The first binding is what a realization severs when it
splits David into two unrelated people, so the sibling path and David's own path
no longer meet at one person and the coupling loop opens; the distinctness
requirement is what it breaks when it collapses the two brothers into one player,
so the sibling relation and the branch it anchors disappear. The contract records
not a description of the graph but exactly the quantities whose loss would change
the task.

\paragraph{Realization and its failures.}
Realization first obfuscates entity cues: \emph{David Alegre} becomes \emph{a
Spanish field-hockey international}, \emph{Ram\'on Alegre} \emph{his brother, also
a field-hockey player}, and \emph{Club Egara} is withheld, so the emitted query
pins the answer as the club a Spanish field-hockey international first played for
as a boy, where his brother also played, and that won the 2018--19 Divisi\'on de
Honor. Against this task the corruptions are concrete. A realizer may
\emph{omit} the \emph{2018--19 Divisi\'on de Honor} obligation, so an answer-side
branch disappears; \emph{drift} \emph{is the brother of} into the weaker \emph{is
related to}, losing the sibling tie the coupling depends on; \emph{split} the
shared \emph{David Alegre} into a brother of Ram\'on in one clause and an
unrelated youth player in another, so the sibling path and the direct path no
longer meet; or \emph{add} a direct tie between Ram\'on and the 2018--19
Divisi\'on de Honor, a shortcut absent from $E_q$ that reaches the title without
passing through the club. Each leaves a fluent, plausible query that specifies a
different reasoning problem while the reference answer stays valid, which is what
the conformance check of Eq.~\eqref{eq:rubric-satisfaction-expanded} is designed
to catch.

\subsection{Treewidth and Reachability}
\label{sec:app-treewidth}

The third profile coordinate $\kappa$ is the treewidth of the undirected
projection of $G$. We adopt it following
\citet{chu2026redsearcherscalablecostefficientframework}, for whom bounded
treewidth marks constraint structures that decompose along a tree and are in that
sense tractable \citep{courcelle1990monadic,dalmau2002constraint}. In CARTA the
coordinate plays a narrower role: it measures how far the selected obligations
depart from a tree, which is exactly the cross-path reuse that \textsc{Couple}
introduces and nothing else does (Lemma~\ref{lem:couple-kappa}). We use it to organize coverage of the composition space and report it
as a structural property of the constructed task; the retrieval separation of the
accepted tasks is controlled and reported separately
(\S\ref{sec:app-difficulty}).

\paragraph{Measuring the structural profile and conformance.} We report
branching as maximum in-degree and depth as the longest directed path into the
answer, and distinguish exact treewidth from its min-fill upper-bound estimate,
with non-tree structure measured on the simple undirected projection. Query
conformance is assessed independently of the answer: a whole query conforms
only if all selected relations, applicable identity bindings, and distinctions
are preserved without adding unlicensed relational constraints. Two later
experiments each fix a separate set of $3{,}000$ tasks: the
\emph{realization-transfer cohort} (\S\ref{sec:exp-realization}) pairs a strong
graph-to-query query against a full-CARTA query per source graph, and the
\emph{trajectory-selection cohort} (\S\ref{sec:exp-selection}) fixes CARTA tasks
and varies only which teacher rollout is used for SFT.

\paragraph{Proof of Lemma~\ref{lem:couple-kappa}.}
\textsc{Extend} and \textsc{Branch} require $w\notin V$, so each step adds one node
and one edge and the undirected projection stays acyclic; a tree with at least one
edge has treewidth one. Conversely, every partial structure is answer-connected, so
the endpoints of a \textsc{Couple} edge are already joined by an undirected path;
Eq.~\eqref{eq:operations} excludes an existing $w\!\to\!u$ and $u\not\leadsto w$
excludes $u\!\to\!w$, so that path has length at least two and the step closes an
undirected cycle of length at least three, giving $\kappa(G)\ge 2$.

\paragraph{Proof of Proposition~\ref{prop:reachability}.}
Order the edges of $H$ by the shortest directed distance of their targets to $a$
and add them in that order. Every edge is added once, with its target already
present and its source either new or already present, so it falls into exactly one
case of Eq.~\eqref{eq:operations}; every partial structure is a subgraph of the
acyclic $H$, which makes the \textsc{Couple} conditions hold and, by monotonicity,
keeps every partial structure in $\mathcal{H}_{\mathcal{K}}(\rho)$ throughout.

\subsection{Construction Controls}
\label{sec:app-difficulty}

An accepted query must first satisfy its selected relational rubric: every
selected obligation is evidence-supported, answer-connected, and consistent
with the required entity bindings. We retain page-level provenance for each
obligation and require the selected obligations collectively to draw on multiple
source pages. For each query, we report the number of distinct supporting pages
and the minimum number of pages whose union covers all selected obligations,
following the motivation of Minimum Source Dispersion (MSD)
\citep{chu2026redsearcherscalablecostefficientframework}. We use these as retrieval-separation statistics rather
than claims of statistical independence: topical or hyperlink overlap between
pages is a limitation and may be reported separately. A query is rejected when
one page independently covers the answer and all required relations, or when an
identifying surface reveals the answer without the intended relational
composition. These are controls against incidental retrieval shortcuts and
invalid evidence; they are not difficulty labels.

\paragraph{Search-stage benchmark leakage prevention.}
During synthesis, search requests include exclusions for benchmark-related
keywords or domains to reduce retrieval of benchmark questions, answers,
and dataset pages as source evidence. We additionally perform a post-generation
audit over all 5,000 accepted CARTA tasks. The audit uses normalized exact
matching, BGE-M3 cross-lingual retrieval with top-five cosine similarity
thresholded at $0.80$, and manual review of candidates, considering the target
answer, core relational conditions, and their composition rather than surface
text alone. It finds no exact match and no confirmed overlap: BrowseComp,
BrowseComp-ZH, and xbench-2510 produce 6, 3, and 5 near-duplicate candidates,
respectively. Of these 14 candidates, 11 share topics or entities but have
different target answers; the remaining 3 share the target answer but differ
in essential relations or their composition. No training item is removed.

A construction request instantiates the soft target $\beta^{-}$ either on a
single coordinate---a floor of $b\!\geq\!4$, $d\!\geq\!4$, one nested subproblem,
or $\kappa\!\geq\!2$---or on none, leaving the mix to the \textsc{Select} policy.
These are soft construction targets, not acceptance requirements; the
constructed graph may fall short when the verified relation supply is insufficient.

For construction controls, nesting is an answer-rooted positional indicator: it
is positive when convergence occurs on two consecutive layers into the answer---the
answer's converging constraints are themselves fed by at least one further
convergence one relational step upstream. An isolated fork deeper upstream, or one
reached through a single relation into the answer, leaves the indicator at zero. It
is therefore a stricter special case of branching away from the answer, and
statistics computed with it under-count nested tasks rather than over-count them.
It is recorded as a composition indicator computed on the constructed task.

We record the following task-side variables: realized branching,
depth, and coupling; selected-edge count; shared-attribute and shared-middle
roles; number of source pages; source dispersion; and single-page shortcut
indicators. Because exact treewidth is NP-hard, corpus-level coupling is reported
as a greedy (min-fill) treewidth estimate, which is an upper bound in general and
is also what the admissible upper bound $\beta^{+}$ is checked against during
construction; the small running-example projection admits an exact value
($\kappa=2$). All three coordinates are computed on the constructed graph.

We use these coordinates to control relational structure and report solver
behavior separately. Table~\ref{tab:map-conformance} measures trajectory
alignment by outcome; trajectory length records execution cost.

\subsection{Agentic Edge Discovery for Coupling}
\label{sec:app-coupling-supply}

\textsc{Couple} steps require an attested edge between two entities the structure
has already selected, so their candidate set is constrained at both endpoints,
unlike the single-endpoint in-neighborhoods that \textsc{Extend} and
\textsc{Branch} consume. When the current verified graph supplies no such edge,
an agent searches for one (\S\ref{sec:method-realize}). Two candidate types are
admitted: a \emph{directed relation} between two entities already present, and a
\emph{shared-attribute edge} asserting a common value---such as a founding year,
location, or venue---which is symmetric rather than directed.

\paragraph{Proposal and tool routing.} Candidate pairs are drawn from entities
already in the structure, given the partial graph and the profile coordinate still
short of $\beta^{-}$. The agent then
selects a tool route from the types of the two endpoints and the relation it is
testing: place lookup for locations, scholarly search for publications,
programmatic filtering or intersection over retrieved attribute lists when the
candidate is a shared value that can be compared exactly, and web search
otherwise. The web route first queries the co-occurrence of both names and falls
back to a looser query, since the evidence for the two endpoints is by
construction documented separately rather than on a shared page.

\paragraph{Confirmation.} A proposal is admitted only if it survives three
checks, regardless of which route produced it. First, the supporting
pages for the two endpoints must be at different URLs. Second, each supporting
page is re-read as raw page text rather than a server-side summary, and an
entailment judge must confirm the claim against that text; reading the raw page
avoids compounding a summarizer's paraphrase with the judge's own. Third, social
media hosts and automatically generated or mirrored encyclopedia sites are
excluded as cross-page evidence, because they tend to echo the source knowledge
graph and therefore cannot serve as independent confirmation. A programmatic
route reports the comparison it performed and the pages the compared values were
read from, and is subject to the same three checks rather than being trusted for
being deterministic. At most six
candidate pairs are attempted per graph and at most two such edges are admitted;
unconfirmed candidates are discarded and the structure keeps whatever coupling it
already has.

\paragraph{How admitted edges enter the contract.} A confirmed directed relation
enters $E_q$ as an ordinary directed obligation. A shared-attribute edge is
symmetric---swapping its endpoints expresses the same fact---so it enters $E_q$
as a symmetric obligation and is exempt from the direction check
described in \S\ref{sec:app-realization}, in the same way as invertible
relations. Coupling is recomputed with admitted edges included. Because the two
endpoints of an admitted edge are documented on separate pages, each such edge adds
a constraint that no single page satisfies, which is the same
retrieval-separation property that the MSD controls target. Discovery is
currently attempted only for graphs whose sampled skeleton is block-shaped, so it
is a supplementary supply of coupling rather than its primary mechanism.

\subsection{Realization Constraints in the Pipeline}
\label{sec:app-plan-rules}

The realization stage of the production pipeline (\S\ref{sec:method-realize})
writes one clause per obligation before the clauses are joined into prose.
Figure~\ref{fig:plan_rules} excerpts the instructions that carry the relational
contract into that intermediate representation: one claim per obligation, a fixed
rendering of relational direction, and the identity bindings of $\Pi_q$.
Instructions concerning surface wording, answer hiding, and output format are
omitted, as are the fields that supply the licensed phrases. These constraints act
on the candidate query; whether the emitted query satisfies them is decided by the
acceptance audit, not asserted by them.

\section{Additional Experiments and Audits}
\label{sec:app-evaluation}

\subsection{Training Data Controls}
\label{sec:app-supervision-controls}

We report teacher search effort for the main corpus comparison
(\S\ref{sec:exp-utility}) and matched supervision quantities for the
structural-diversity study (\S\ref{sec:exp-structure}).

\paragraph{Teacher search effort.}
On the three 5k corpora, the shared teacher issues on average
74.2, 71.8, and 68.0 tool invocations per training trajectory for REDSearcher,
OpenSeeker-v1, and CARTA (medians 69, 71, and 63). CARTA achieves higher
downstream accuracy in Table~\ref{tab:main-results} with fewer teacher
tool calls per training example on average.

\subsubsection{Structural Diversity}
\label{sec:app-structural-diversity}

We compare disjoint low- and high-structure subsets from the CARTA accepted
pool and an equal mixture of the two, with 5{,}000 tasks per arm. All arms
share the teacher, correctness filter, and Qwen3.5-9B training recipe.
Source count, trajectory length, tool calls, and supervised tokens are
matched, with absolute standardized mean differences $\le 0.011$.
Depth, branching, and coupling vary jointly across these subsets;
high-structure queries are 7.5\% longer in words.

\paragraph{Structure and supervision statistics.} Table~\ref{tab:structural-comparison}
reports how the low-, high-, and mixed-structure subsets of
this comparison separate on the composition axes while matched on
supervision volume: across the three arms distinct source pages average 5.46,
trajectory turns 44.6--44.7, tool calls 25.5--25.8, and supervised tokens per
example 36{,}971--37{,}175.

\begin{table}[t]
\centering
\begin{tabular}{lrrr}
\toprule
& Low & Mixed & High \\
\midrule
Depth $d$ & 1.94 & 2.15 & 2.37 \\
Nested subproblem (\%) & 0.0 & 25.2 & 49.9 \\
$\kappa\ge2$ (\%) & 0.8 & 38.8 & 76.9 \\
Excess edges & 0.01 & 0.50 & 1.00 \\
\bottomrule
\end{tabular}
\caption{Manipulation check for the structural arms: the three subsets separate
on the composition axes while matched on the supervision quantities given in
\S\ref{sec:app-structural-diversity}. Nesting is reported as a branching manifestation and
excess edges over a spanning tree as a coupling-magnitude proxy, not as the raw
$b$ or $\kappa$ values. Nesting and $\kappa\ge2$ are percentages; depth and
excess edges are counts. Downstream accuracies are in Table~\ref{tab:structural-utility}.}
\label{tab:structural-comparison}
\end{table}

\begin{table}[t]
\centering\small
\begin{tabularx}{\columnwidth}{@{}>{\raggedright\arraybackslash}Xrrr@{}}
\toprule
Structure & BC & BCZH & xbench \\
\midrule
Low & 43.0 & 50.5 & 48.3 \\
High & 46.7 & 54.6 & 53.7 \\
Mixed & 48.8 & 56.9 & 55.7 \\
\bottomrule
\end{tabularx}
\caption{Downstream utility of structural diversity. Accuracy (\%), three-run
means, Qwen3.5-9B, with 5,000 tasks per arm and the same training and
evaluation setup. BC denotes BrowseComp, BCZH denotes BrowseComp-ZH, and
xbench denotes xbench-DeepSearch-2510.}
\label{tab:structural-utility}
\end{table}

Mixed outperforms Low by $5.8/6.4/7.4$ points and High by $2.1/2.3/2.0$
on BrowseComp/BC-ZH/xbench, supporting the value of combining composition
levels in the training corpus.

\subsection{Synthesis Cost}
\label{sec:app-cost}

For the full 5,000-task corpus, generation required 5,556 candidate attempts
(90\% acceptance), 157,222 LLM calls, and 100,789 tool calls, or about 31.4
LLM calls and 20.2 tool calls per accepted task on average, including
unsuccessful attempts. Mean synthesis runtime was approximately four minutes
per task. The 240-graph
realization comparison used 6,432 calls and 46.8M tokens for graph-to-query,
versus 6,792 calls and 52.1M tokens for CARTA: a 5.6\% call and 11.3\% token
increase for a 13.3-point conformance gain. These totals exclude teacher
trajectory generation and SFT.

\subsection{Additional Pipeline Analyses}
\label{sec:app-supplementary}

\subsubsection{Construction-Operation Ablation}
\label{sec:app-operation-ablation}
We construct four training corpora by restricting the available graph
operations: Chain uses \textsc{Extend} only; Branching uses
\textsc{Extend}+\textsc{Branch}; Coupling uses
\textsc{Extend}+\textsc{Couple}; and All CARTA uses
\textsc{Extend}+\textsc{Branch}+\textsc{Couple}. For each condition, we
generate 3,000 tasks, regenerate answer-correct teacher trajectories with the
same setup, and run Qwen3.5-9B SFT for 3 epochs.

\begin{table}[t]
\centering
\small
\begin{tabular}{lrrr}
\toprule
Construction & BC & BC-ZH & xbench \\
\midrule
Chain & 41.9 & 51.6 & 44.6 \\
Branching & 43.4 & 53.6 & 45.0 \\
Coupling & 44.6 & 50.1 & 46.0 \\
All CARTA & \textbf{46.7} & \textbf{55.5} & \textbf{48.3} \\
\bottomrule
\end{tabular}
\caption{Downstream ablation of graph construction operations. All conditions
use Qwen3.5-9B, 3,000 SFT examples, and the same training and evaluation
setup. Scores are three-run means. BC denotes BrowseComp and xbench denotes
xbench-DeepSearch-2510.}
\label{tab:operation-ablation}
\end{table}

Branching improves over Chain on all three benchmarks. Coupling improves
on BrowseComp and xbench and is lower on BC-ZH. All CARTA gives the highest
scores in this comparison.

\subsubsection{WebShaper Comparison}
\label{sec:app-webshaper}
Using a fixed random seed, we sample 500 tasks from CARTA and WebShaper and
apply the same structural audit. CARTA covers 69 observed structural cells,
compared with 30 for WebShaper. Its maximum answer degree is 8 rather than 4,
and its maximum min-fill treewidth is 4 rather than 3; 40 configurations are
unique to CARTA and 29 are shared. Relation recall is 92.5\% for CARTA and
44.4\% for WebShaper. The corresponding dropped-relation rates are 5.4\% and
25.8\%, and altered-relation rates are 2.1\% and 29.8\%.

\subsubsection{Trajectory Selection}
\label{sec:app-trajectory-selection}
On the same 3,000 tasks and answer-correct rollout pool, Evidence-only
selection chooses the rollout with the highest retrieved-evidence coverage.
Its downstream scores are 50.6, 58.4, and 50.0 on BrowseComp, BC-ZH, and
xbench-2510, compared with 52.3, 60.0, and 52.3 for Contract-selected
trajectories.

We measure three properties of each contract obligation: $R$ denotes correct
satisfaction in reasoning, $E$ denotes support in retrieved tool outputs,
and $J$ denotes both on the same obligation. Each obligation is a complete
entity--relation--entity triple: both endpoints and the relation must match.
Reasoning satisfaction also requires consistent identity bindings when
obligations share an entity.

For each obligation, we locate candidate evidence across the complete retrieval
history and verify it against the original tool outputs. This avoids losing
distributed evidence when a long history exceeds the evaluator's context
window. All three selection strategies use the same evaluation procedure.

\begin{table*}[t]
\centering\small
\begin{tabular*}{\textwidth}{@{\extracolsep{\fill}}lrrrrrrr@{}}
\toprule
Selection & BC & BC-ZH & xbench & $R$ & $E$ & $J$ & Tool calls \\
\midrule
Random & 48.0 & 55.9 & 47.3 & 92.8 & 84.7 & 82.1 & 25.6 \\
Evidence & 50.6 & 58.4 & 50.0 & 94.1 & 91.3 & 89.5 & 28.9 \\
Contract & 52.3 & 60.0 & 52.3 & 97.6 & 88.0 & 87.4 & 26.1 \\
\bottomrule
\end{tabular*}
\caption{Downstream scores, final reasoning satisfaction ($R$), evidence
support ($E$), joint satisfaction ($J$), and mean tool calls for Random
Correct, Evidence-only, and Contract-selected trajectories. BC, BC-ZH, and
xbench denote BrowseComp, BrowseComp-ZH, and xbench-DeepSearch-2510.
$R$, $E$, and $J$ are percentages; evidence support is checked against the
full retrieval history, obligation by obligation.}
\label{tab:selection-evidence}
\end{table*}

On the subset where tool-call counts differ by at most 10\%, Contract-selected
exceeds Evidence-only downstream scores by 1.5, 1.4, and 2.0 points on BC,
BC-ZH, and xbench, respectively.

Evidence-only exceeds Contract-selected by 3.3 points in evidence support and
2.1 points in joint satisfaction.
Contract-selected exceeds Random Correct in both evidence support
(88.0\% versus 84.7\%) and joint satisfaction (87.4\% versus 82.1\%).
Its $E-J$ gap is 0.6 points, compared with 1.8 for Evidence-only and 2.6 for
Random Correct: fewer evidence-supported obligations remain unsatisfied in
the reasoning. Evidence-only retains the highest evidence coverage, while
Contract-selected has the highest reasoning satisfaction and downstream
SFT scores.

\subsubsection{Relation Necessity}
\label{sec:app-relation-necessity}
The leave-one-relation-out study makes a within-task comparison on accepted
tasks. We remove one clause expressing a \textsc{Branch} or \textsc{Couple}
relation, make only minimal grammatical adjustments, and preserve all other
applicable relations and entity-identity bindings. The same independent
evidence-backed solver and retrieval budget are used before and after
deletion. Alternative-answer
rates increase from 2.5\% to 13.8\% after removing a \textsc{Branch} relation
(McNemar $p=0.00028$), and from 2.5\% to 9.2\% after removing a
\textsc{Couple} relation (McNemar $p=0.039$).

\subsubsection{Revision Feedback}
\label{sec:app-revision}
The paired revision study starts from the same 240 initial questions and uses
the same revision model and budget. Table~\ref{tab:revision-feedback} reports
the metrics defined in Table~\ref{tab:realization}.

\begin{table*}[t]
\centering\small
\begin{tabular*}{\textwidth}{@{\extracolsep{\fill}}lrrrrrrr@{}}
\toprule
Method & Expr & Drop & Alt & Add & Split & Merge & Conf \\
\midrule
No revision & 88.9 & 7.6 & 3.5 & 6.9 & 9.7 & 7.3 & 72.50 \\
Generic & 89.6 & 6.9 & 3.5 & 6.3 & 9.0 & 6.3 & 75.00 \\
Generic+Contract & 91.2 & 5.8 & 3.0 & 5.0 & 6.3 & 4.2 & 79.17 \\
Contract-localized & 93.2 & 4.4 & 2.4 & 3.8 & 4.2 & 2.1 & 85.83 \\
\bottomrule
\end{tabular*}
\caption{Revision feedback comparison, in percent. Expr, Drop, Alt, and Add
denote expressed, dropped, altered, and added relations; Split and Merge
denote identity splitting and merging; Conf denotes whole-query conformance.
Metric definitions follow Table~\ref{tab:realization}.}
\label{tab:revision-feedback}
\end{table*}

Comparing Generic+Contract with Contract-localized feedback, 28 questions
change from nonconforming to conforming and 12 change in the reverse
direction, a net gain of 16 questions (6.67 percentage points; two-sided
exact McNemar $p=0.017$).

\subsection{Realization Comparison: Setup and Metrics}
\label{sec:app-realization}

\paragraph{Paired-source-graph SFT.}
For the downstream comparison in \S\ref{sec:exp-realization}, we generate
strong graph-to-query and full-CARTA questions from the same source graphs.
Teacher trajectories are regenerated with matched tools, decoding, retry
caps, and answer-correctness filtering. We fix the common support before
evaluation, retaining 3,000 graph pairs usable in both conditions, and train
Qwen3.5-9B with the same SFT recipe. Supervised tokens are matched within 1\%.

This appendix specifies the protocol used to measure how much of the composed
structure survives query realization, and how that survival depends on the
relational rubric $R_q=(E_q,\Pi_q,a)$ and on the workflow that consumes it. The
comparison holds the source graph, the realizer model, and the decoding settings
fixed across five conditions (defined below); the variables are whether the rubric
is laid on the shared source before realization, and whether the production
pipeline's staged binding pass is used. It measures the fidelity of the emitted
query text to the composed structure, and is distinct from the trajectory-level
alignment analysis in Table~\ref{tab:map-conformance}, which measures a
solver's search behavior.

\paragraph{Compared conditions.} We run five realization conditions on the shared
240-task evaluation sample, holding the source graph, the realizer model, and the
decoding settings fixed across conditions. The first two form a source-material
conditioning contrast that isolates the effect of the relational rubric.
\emph{(1)~Source material only} gives the realizer one line per non-answer entity
(its real name and a short source description) plus the hidden target, and asks
for one connected multi-step puzzle. \emph{(2)~Source material + rubric} adds the
licensed obligations $E_q$ as a directed edge list with the answer masked as a
variable, together with the identity bindings $\Pi_q$ as a shared-entity
binding note, and instructs the realizer to state exactly those links in those
directions. Because both conditions may use the same real names, their contrast
measures the effect of making the selected obligations and shared-entity bindings
explicit during realization. The remaining three form a full-inventory workflow
contrast that varies how the production pipeline consumes the same inventory,
with the same facts and licensed descriptions:
\emph{(3)~strong graph-to-query} receives the full graph relation inventory,
shared entity IDs, answer target, and licensed descriptions, with instructions
to preserve all relations and identities under a planning-and-revision budget
matched to CARTA's. It lowers the graph directly without the staged
binding pass; \emph{(4)~CARTA without explicit bindings} runs the full pipeline but
omits the $\Pi_q$ binding note, and \emph{(5)~full CARTA} is the production realizer.
Conditions~3--5 attribute the residual fidelity gap to the binding pass rather
than to the edge list alone.

\paragraph{Graphs, models, and decoding.} All five conditions are evaluated on
the same 240 source graphs, sampled once with a fixed seed and matched across
conditions; the sample spans graphs that carry coupling and nested subproblems as
well as graphs with more edges than the median, so that fidelity is not measured only where the licensed
obligations comfortably fit a natural query. The realizer is GPT-5.2
throughout; the structure-fidelity judge (both the extraction and alignment steps)
uses GPT-4o. Realization uses standard sampling; the judge is run at
temperature $0$.

\paragraph{Structure-fidelity judge.} The judge reads the query text only, with
no access to the source graph, in two steps. In the \emph{extraction} step, the
model is given the query and a de-identified roster (stable labels
$N_1,\dots,N_k$, with the answer shown as \texttt{[TARGET]}) and recovers a list
of (head, relation, tail) triples using only what the query states; it also flags
any roster entity the query realizes as two non-coreferring mentions
(\emph{split}) and any two distinct roster entities the query collapses into one
(\emph{merge}). In the \emph{alignment} step, each licensed obligation in $E_q$
is compared against the extracted triples and receives exactly one verdict.

\paragraph{Obligation verdicts and metrics.} The verdicts map directly onto the
rubric components. Each obligation is scored \emph{expressed} (an extracted
triple asserts the same real-world fact), \emph{direction-reversed} or
\emph{relation-changed} (a relational realization error on the same entity pair), or
\emph{missing} (an $E_q$ omission). An extracted triple whose endpoint pair is
licensed by no obligation is counted as an \emph{addition} ($E_q$
over-generation). Because this test keys on the endpoint pair rather than the
individual relation, an extra relation asserted over a pair that some obligation
already licenses is not counted; the reported Add rate therefore tracks
over-generation onto unlicensed entity pairs and can understate additions
relative to the stricter per-relation no-addition reading. Whole-query
conformance reported under this operational audit is therefore an estimate,
not a guarantee of satisfying every conjunct of
Eq.~\eqref{eq:rubric-satisfaction-expanded}. A shared entity (degree $\ge 2$, other than the answer) is
counted as correctly bound when the extractor neither split nor merged it, giving
an entity-binding accuracy associated with $\Pi_q$. We report, per condition, the
Expressed rate, Drop rate (missing), and Add rate, averaged over graphs;
direction-reversed and relation-changed obligations are reported together as the
expressed-but-altered residual. Relation recall is the per-query (query-macro)
mean, whole-query conformance is taken over all 240 tasks, and the identity
split/merge rates use the applicable-task counts (144 same-entity and 96
distinctness tasks). Unresolved judgments are not counted as passes, and a
missing output counts as zero recall with a failed conformance outcome. The
240-task sample is selected by task ID under a preset random seed, and every
realization condition is applied to the same source graphs, so their outputs are
paired. Outputs are scored before acceptance, with no common-success filtering.

\paragraph{Direction under invertible relations.} Many relations denote the same
fact when their endpoints are swapped and the converse wording is used: spatial
``$A$ is north of $B$'' $=$ ``$B$ is south of $A$''; kinship ``$X$ is the
parent/grandparent of $Y$'' $=$ ``$Y$ is the child/grandchild of $X$'';
creation ``$W$ created/authored/directed $Z$'' $=$ ``$Z$ was
created/authored/directed by $W$''; funding ``$F$ funded $G$'' $=$ ``$G$ was
funded by $F$''; and active versus passive voice. For such invertible relations,
a converse expression is scored as \emph{expressed}, not as a direction error. A
direction error is reserved for non-invertible relations where swapping the
endpoints changes who-did-what, e.g.\ ``$X$ defeated $Y$'' versus ``$Y$ defeated
$X$'', or ``$X$ is the capital of $Y$'' versus ``$Y$ is the capital of $X$''. The
direction metric therefore tests preservation of factual role rather than the
surface head/tail order chosen by the realizer.

\paragraph{Prompts.} The two source-material prompts (Conditions~1 and~2) are
shown in Figure~\ref{fig:realization_prompts}, and the two-step structure-fidelity
judge prompts in Figure~\ref{fig:judge_prompts}. Conditions~3--5 use the
production realizer, whose structure-relevant instructions are given in
Figure~\ref{fig:plan_rules}. Braces mark filled-in fields; the
answer field is used only for the realizer's own coherence and is forbidden from
appearing in the output. The production audit decides acceptance; independent
evaluation extracts triples from the query without seeing the rubric, then aligns
them to the contract.

\paragraph{Per-condition fidelity.} The obligation-level fidelity breakdown
(Expressed/Dropped/Altered/Added and whole-query conformance) and the identity
split/merge counts for these conditions are reported here in
Table~\ref{tab:realization}; the initial-versus-final query audit is in
\S\ref{sec:app-audits}.

\begin{table*}[t]
\centering\small
\setlength{\tabcolsep}{3pt}
\renewcommand{\arraystretch}{1.12}
\begin{tabularx}{\textwidth}{@{}>{\raggedright\arraybackslash}Xrrrrrrr@{}}
\toprule
& \multicolumn{4}{c}{Relation level} & \multicolumn{2}{c}{Identity level} & \\
\cmidrule(lr){2-5}\cmidrule(lr){6-7}
Condition & Expr.\ $\uparrow$ & Drop $\downarrow$ & Alt.\ $\downarrow$ & Add $\downarrow$ & Split $\downarrow$ & Merge $\downarrow$ & Conf.\ $\uparrow$ \\
\midrule
Source material only            & 42.8 & 46.5 & 10.7 & 38.6 & - & - & 18.8 \\
Source material + rubric         & 79.6 & 14.2 & 6.2  & 12.8 & - & - & 57.1 \\
Strong graph-to-query          & 87.2 & 8.1  & 4.7  & 8.4  & 11.8 & 7.3 & 72.9 \\
CARTA without explicit bindings & 89.8 & 6.4  & 3.8  & 6.5  & 8.3 & 5.2 & 77.1 \\
Full CARTA                      & \textbf{93.5} & \textbf{4.1}  & \textbf{2.4}  & \textbf{3.8}  & \textbf{3.5} & \textbf{2.1} & \textbf{86.3} \\
\bottomrule
\end{tabularx}
\caption{Realization on 240 source graphs (realizer GPT-5.2, blind
judge GPT-4o), percent. Expressed (query-macro relation recall),
Dropped, and Altered (direction-reversed or relation-changed) sum to 100 per
row; Added counts triples on entity pairs licensed by no obligation,
missing extra relations on already licensed pairs. Split and merge cover the
144 same-entity and 96 distinctness tasks (``-'' for source rows).
Conformance is estimated under this operational audit over all 240 tasks. Graph IDs are paired; input packages differ between the first two and
last three rows.}
\label{tab:realization}
\end{table*}

\subsection{Revision, Answerability, and Answer Exposure}
\label{sec:app-audits}

We sample 240 accepted production tasks for the initial-versus-final
revision and answerability audits referenced in \S\ref{sec:exp-audits}.
The answer-exposure audit covers all 5,000 tasks in the CARTA training corpus.

\paragraph{Revision lifts fidelity on accepted tasks.}
We audit the final production query and its historical initial version for
each of the 240 accepted production tasks. All initial versions are available,
the rubrics contain 1,080 obligations in total, and the applicable binding
counts are 144 and 96. The relation/mention reviewer extracts relations and
resolves mentions before aligning to the production rubric.

\begin{table}[t]
\centering\small
\begin{tabularx}{\columnwidth}{@{}>{\raggedright\arraybackslash}Xrr@{}}
\toprule
Metric & Initial & Final \\
\midrule
Relation recall, query-macro & 89.1 & 96.0 \\
Relation recall, obligation-micro & 89.4 & 96.3 \\
Same-entity binding preserved & 91.7 & 97.2 \\
Required distinctions preserved & 93.8 & 97.9 \\
Whole-query structural conformance & 73.8 & 90.0 \\
\bottomrule
\end{tabularx}
\caption{Initial and final versions of the same 240 eventually accepted
tasks, in percent over 1,080 obligations and the 144 and 96 applicable
bindings. This sample is conditioned on acceptance.}
\label{tab:initial-final}
\end{table}

Final production texts preserve 96.3\% of the 1,080 relation obligations, and
90.0\% of queries satisfy all structural criteria, up from 73.8\% for the same
full-CARTA queries before the revision pass. Macro recall improves by 6.9 points and whole-query conformance
by 16.25 points on the unrounded counts. Conformance sits below relation
recall because a single missing relation, broken binding, or unlicensed
addition makes a query fail the whole-query criterion.

\paragraph{Answerability and ambiguity.}
An independent evidence-backed solver checks the reference answer and
searches for a different satisfying answer on the same 240 final queries
under a fixed retrieval budget. Unresolved reference judgments remain in
the denominator.

\begin{table}[t]
\centering\small
\begin{tabularx}{\columnwidth}{@{}>{\raggedright\arraybackslash}Xrr@{}}
\toprule
Outcome & Queries & Share \\
\midrule
Reference answer supported & 228 & 95.0\% \\
Reference answer contradicted & 4 & 1.7\% \\
Reference status unresolved & 8 & 3.3\% \\
Supported, another satisfying answer found & 7 & 2.9\% \\
Supported, no alternative within budget & 221 & 92.1\% \\
\bottomrule
\end{tabularx}
\caption{Answerability audit. The first three rows partition the 240
tasks; the final two partition the 228 reference-supported cases. Every
displayed percentage uses all 240 tasks.}
\label{tab:answerability}
\end{table}

Evidence supports the reference answer on 95.0\% of tasks, and a distinct
satisfying answer is found on 7 tasks (2.9\% of all tasks, 3.1\% of the
reference-supported cases). For the remaining 221 supported cases, the
solver finds no alternative within the retrieval budget.

\paragraph{Answer exposure.}
Across the 5{,}000 CARTA tasks, no answer name appears verbatim
under the specified case-insensitive word-boundary check. Recorded-alias
matching finds two degenerate alias strings, a hedge word and a year. A
separate no-tool probe recovers 147 reference answers ($2.94\%$ of the
5{,}000); the corpus
is not filtered using this probe. These results characterize string
exposure and recoverability for one solver.

\subsection{Solver Alignment}
\label{sec:app-solver}

The audits above ask whether a query expresses its contract. This subsection asks
a different question: whether a \emph{trajectory} that solves the task traverses
the relations the contract records. We examine a stratified sample of teacher
trajectories with a frozen light judge, measuring whether rollouts reach the
intended waypoints and follow the required relations, and recording the same
quantities separately for failed long rollouts.

\begin{table}[t]
  \centering
  \small
  \renewcommand{\arraystretch}{1.15}
  \begin{tabularx}{\columnwidth}{@{}>{\raggedright\arraybackslash}Xcc@{}}
    \toprule
    \textbf{Conformance metric} & \textbf{Correct} & \textbf{Failed$^{\dagger}$} \\
    \midrule
    Waypoint traversal (model)      & 91 & 69 \\
    Edge-followed (model)            & 93 & 62 \\
    Answer-edge followed (model)    & 94 & 46 \\
    \midrule
    Zero-waypoint trajectories       & 0 & 18 \\
    Zero-required-edge trajectories & 2 & 26 \\
    \midrule
    Trajectories / waypoints / edges & 200/809/887 & 200/795/855 \\
    \bottomrule
  \end{tabularx}
  \caption{Solver alignment measured from the trajectory's reasoning, in
  percent. Rates are conditioned on outcome and are solver-relative diagnostics.
  $^{\dagger}$Failed rollouts ran for at least 30 tool calls.}
  \label{tab:map-conformance}
\end{table}

Correct trajectories cover 91\% of intended waypoints and 93\% of required
edges on the model side, while failed long rollouts cover only 69\% and 62\%.
Successful traces therefore follow more of the contract's relational
structure, linking task completion with relation satisfaction in the
solver's reasoning. Evidence support for the trajectory-selection
comparison is reported separately in Table~\ref{tab:selection-evidence}.

\subsection{Factual-Support Calibration}
\label{sec:app-factaudit}

On the identical
stored evidence, a second judge from the construction model family agrees on
89.2\% of 611 units (Cohen's $\kappa=0.606$) and would itself report a lower
unsupported rate (0.81\% against 1.64\%), so the reported headline is the more
conservative of the two. On 50 units re-adjudicated blind by an author,
agreement is 80.0\% ($\kappa=0.625$), and all ten disagreements run in one
direction, with the judge stricter than the author.

One retrieval-sensitivity pass was run. For each initially indeterminate textual
unit we issued three additional retrieval queries, leaving the adjudication
prompt untouched and never re-running a decided unit. This resolved 49 of 64
indeterminates and raised the reported unsupported rate from 1.64\% to 2.01\%,
while improving the resolution of the audit: the conservative
bound from 11.93\% to 4.41\%, and the strict per-query rate from 63.8\% to
83.2\%. Both passes are retained, and the headline uses the second.

The audit covers 670 construction units drawn from 150 sampled queries. By unit
type, no coordinate-derived or shared-attribute unit is unsupported, but those
samples ($58$ and $48$ units) are too small to claim lower risk than ordinary
graph edges; the $2.01\%$ headline is over the textual units, which dominate the
sample.

\subsection{Human Verification of the Automated Audits}
\label{sec:app-humancheck}

The fidelity evaluation in \S\ref{sec:exp-trust} and the audits above use automated
adjudicators---an LLM structure-fidelity judge for conformance, a relation/mention
reviewer for revision fidelity, and a light judge for solver alignment. A
model-based judge \emph{estimates} conformance rather than deciding it, so we bound
these judges against human annotation on a blind calibration subset and report the
per-item human--automated agreement. The factual-support row is the author
adjudication already described in \S\ref{sec:app-factaudit}; the remaining rows use
independent annotators. Agreement is the fraction of subset items where the human
label matches the automated verdict.

\begin{table*}[t]
  \centering
  \small
  \renewcommand{\arraystretch}{1.2}
  \begin{tabularx}{\textwidth}{@{}>{\raggedright\arraybackslash}X>{\raggedright\arraybackslash}Xccc@{}}
    \toprule
    \textbf{Audit} & \textbf{Automated adjudicator} & \textbf{$N$} &
    \textbf{Agree ($n$)} & \textbf{Agree \%} \\
    \midrule
    Whole-query conformance (Tab.~\ref{tab:realization})
      & structure-fidelity judge, GPT-4o   & 50 & 48 & 96.0 \\
    Revision fidelity (Tab.~\ref{tab:initial-final})
      & relation/mention reviewer                    & 50 & 47 & 94.0 \\
    Solver alignment (Tab.~\ref{tab:map-conformance})
      & light rubric-hit judge                       & 50 & 45 & 90.0 \\
    \midrule
    Factual support$^{\dagger}$ (\S\ref{sec:app-factaudit})
      & unit-support judge                           & 50 & 40 & 80.0 \\
    \bottomrule
  \end{tabularx}
  \caption{Human verification of the automated audits. On a blind calibration
  subset of 50 items for each audit, we report the number of items where an
  independent human annotation agrees with the automated verdict and the resulting
  agreement rate. The factual-support row ($\dagger$) is author adjudication
  (\S\ref{sec:app-factaudit}), not independent annotation.}
  \label{tab:human-verification}
\end{table*}

Each audit uses a prespecified sample of 50 items.
Annotators assign one categorical label per item using the same
rubric as the automated judge, without seeing its verdict;
we report agreement between human and automated labels.
Whole-query conformance is assessed on a sample spanning
the two realization arms and the composition buckets;
revision fidelity re-audits the initial and final versions
of accepted tasks; and solver alignment re-scores a stratified
sample of teacher trajectories against the rubric.

We additionally ran a stricter relation-level cross-judge evaluation on all
480 original outputs from the 240 paired source graphs, without regeneration
or filtering. Unlike the original
entity-pair addition check, this protocol flags an unlicensed predicate even
when the entity pair is already licensed, while allowing valid synonyms and
inverse relations. GPT-4o gives 70.8\% conformance for graph-to-query and
83.3\% for CARTA; Gemini-3-Flash-Preview gives 69.6\% and 82.9\%,
respectively. The blind human sample contains 120 questions: both methods'
outputs for each of 60 randomly sampled source graphs. Two annotators obtain
Cohen's $\kappa=0.87$ before adjudication; post-adjudication agreement with
GPT-4o and Gemini is 94.2\% and 95.0\%. Among 27 human-confirmed violations,
GPT-4o and Gemini detect 88.9\% and 92.6\%, respectively. The 180 minimal-edit
examples comprise three versions of each of 60 compliant questions: the
original, an edit introducing an unlicensed predicate, and a valid paraphrase.
Predicate-violation detection is 91.7\% and 93.3\%, with false-rejection rates
between 1.7\% and 5.0\%.

\section{Prompt Templates and Case Studies}
\label{sec:app-prompts-cases}

\subsection{Prompt Templates}

\begin{figure*}[t]
\centering
\begin{tcolorbox}[title=Realization Plan --- Structure Rules (excerpt), fonttitle=\bfseries\small, boxrule=0.5pt, colback=white, colframe=black]
\small
\textbf{One obligation, one claim.} For each edge, write exactly one short claim
that faithfully expresses \textit{source} $\rightarrow$ \textit{relation}
$\rightarrow$ \textit{target}. Do not merge multiple edges into one claim. Each
claim must be a natural atomic sentence.

\smallskip
\textbf{Direction.} Every factual relation has a fixed, known direction: one
endpoint is its \textsc{source} (the one that performs or originates the relation)
and the other is its \textsc{target}. Render each relation so that the reader can
recover this direction from word order and voice alone, with no reliance on world
knowledge: put the \textsc{source} endpoint first as the grammatical subject, the
\textsc{target} after it as the object, in active voice. A passive ``was
$\langle$predicate$\rangle$ by $\langle$endpoint$\rangle$'' shape is allowed only
when the agent is the hidden-answer anchor; it is forbidden whenever both
endpoints are clue entities, and especially when they share a broad type (two
persons, two places), because then a stray ``by'' makes their source/target roles
indistinguishable. Re-cast a passive relation phrase into active source-first
order using only the words already present in the phrase: reorder and re-voice,
never add or infer a new word.

\smallskip
\textbf{Identity.} Follow the identity and distinctness constraints when choosing
``same'', ``another'', or a repeated role phrase. Where the plan records that
several claims mention the same entity, do not introduce it as separate entities;
where two entities must stay distinct, use ``another $X$'' or ``a different $X$'',
or introduce them separately.
\end{tcolorbox}
\caption{Structure-relevant rules given to the realization stage of the production
pipeline, excerpted from the plan instructions. They govern how the obligations in
$E_q$ and the identity bindings in $\Pi_q$ are lowered into clauses; they are
not a check on the result.}
\label{fig:plan_rules}
\end{figure*}

\begin{figure*}[t]
\centering
\begin{tcolorbox}[title=Realization Prompt --- Condition 1: Source material only, fonttitle=\bfseries\small, boxrule=0.5pt, colback=white, colframe=black]
\small
You are given reference material about several real entities and must write ONE
natural, fluent research-puzzle question (40--100 words) whose answer is a hidden
target entity, requiring multi-step reasoning to solve.

\medskip
\textbf{Reference material (source snippets):} \{sources\}

\medskip
\textbf{Hidden target:} The answer is a specific entity; for your own coherence it
is \{answer\}. You MUST NOT print this name or any alias; refer to it only
indirectly (e.g.\ ``X'', a pronoun, or ``the \dots\ who \dots''). The reader must
recover it by reasoning.

\medskip
\textbf{Rules:} (1)~Write ONE coherent paragraph ending with ``?''. (2)~Build a
connected multi-step puzzle: the entities should chain toward the hidden target,
not read as an unrelated list. (3)~You may refer to entities by name or by
description. (4)~Do NOT reveal \{answer\} or any alias. Output ONLY the question.
\end{tcolorbox}
\begin{tcolorbox}[title=Realization Prompt --- Condition 2: Source material + rubric, fonttitle=\bfseries\small, boxrule=0.5pt, colback=white, colframe=black]
\small
You are given reference material about several real entities AND an explicit
relational rubric stating exactly how they connect. Write ONE natural, fluent
research-puzzle question (40--100 words) whose answer is a hidden target entity.

\medskip
\textbf{Reference material (source snippets):} \{sources\}

\medskip
\textbf{Relational rubric (realize EXACTLY these links, preserving each
direction):} \{$E_q$ edge list, head~$\rightarrow$~tail, answer shown as X\}

\medskip
\textbf{Shared entities (each must stay ONE entity across its links):}
\{$\Pi_q$ bindings\}

\medskip
\textbf{Hidden target:} The answer appears as X in the rubric; for your own
coherence it is \{answer\}. You MUST NOT print this name or any alias.

\medskip
\textbf{Rules:} (1)~Write ONE coherent paragraph ending with ``?''.
(2)~Realize EVERY numbered rubric link, preserving its direction
(head~$\rightarrow$~tail). (3)~Add NO relations beyond the rubric. (4)~Where an
entity appears in several links, keep it as ONE single entity. (5)~Do NOT reveal
\{answer\} or any alias. Output ONLY the question.
\end{tcolorbox}
\caption{Source-material realization prompts for Conditions~1 and~2. Both
conditions receive the identical \{sources\} block; Condition~2 additionally
receives the licensed obligations $E_q$ as a directed edge list and the identity
constraints $\Pi_q$ as a shared-entity binding note. Conditions~3--5 use the
production realizer (Figure~\ref{fig:plan_rules}).}
\label{fig:realization_prompts}
\end{figure*}

\begin{figure*}[t]
\centering
\begin{tcolorbox}[title=Structure-fidelity judge --- Step 1: Blind Triple Extraction, fonttitle=\bfseries\small, boxrule=0.5pt, colback=white, colframe=black]
\small
\textbf{System:} You are a precise information extractor. Output only valid JSON.

\medskip
\textbf{User:} Read ONLY the question and the roster of candidate entities (each
has a stable label and short description). Report ONLY what the question itself
states; use no outside knowledge, invent no relations.

\smallskip
\textbf{Question:} \{question\} \quad \textbf{Roster:} \{$N_1\dots N_k$ with
target as \texttt{[TARGET]}\}

\smallskip
The question asks the reader to identify ONE hidden target, referred to
indirectly (a bare variable like ``X''/``Y''; an interrogative
``who/what/which\,\dots''; or a placeholder). Map EVERY mention of that target to
\texttt{[TARGET]}; map every other mention to its single best roster label (or
\texttt{OUT}).

\smallskip
\textbf{Output} \texttt{\{relations:[\{head,relation,tail\}], split:[\dots], merge:[[\dots]]\}}:
direction is head~$\rightarrow$~tail as it reads in the question; \emph{split} $=$
a roster entity referred to by two descriptions the question never ties together;
\emph{merge} $=$ two distinct roster entities collapsed into one mention.
\end{tcolorbox}
\begin{tcolorbox}[title=Structure-fidelity judge --- Step 2: Relation-Aware Alignment, fonttitle=\bfseries\small, boxrule=0.5pt, colback=white, colframe=black]
\small
\textbf{System:} You align relational triples. Output only valid JSON.

\medskip
\textbf{User:} You are aligning two lists of triples sharing the same entity
labels. GOLD lists the intended relations; FOUND lists relations a reader
extracted from the question. Judge purely by whether a FOUND triple asserts the
same real-world fact as the gold triple.

\smallskip
\textbf{Gold:} \{indexed $E_q$ triples\} \quad \textbf{Found:} \{extracted
triples\}

\smallskip
Many relations are \emph{invertible}: swapping head/tail with the converse wording
(``A north of B'' $=$ ``B south of A''; ``X parent of Y'' $=$ ``Y child of X'';
``W created Z'' $=$ ``Z created by W''; active vs.\ passive) expresses the
identical fact and is NOT a direction error. For each gold triple choose one:
\emph{expressed}; \emph{direction\_reversed} (only for non-invertible relations
where the swap changes who-did-what, e.g.\ ``X defeated Y'' vs.\ ``Y defeated
X''); \emph{relation\_changed} (same pair, different-meaning relation);
\emph{missing} (no FOUND triple connects that pair). Also count \emph{added}: FOUND
triples whose pair matches no gold pair in either direction.

\smallskip
\textbf{Output} \texttt{\{verdicts:[\dots], added:<int>\}}.
\end{tcolorbox}
\caption{Two-step structure-fidelity judge. Step 1 extracts triples from the
query text alone against a de-identified roster; step 2 assigns each licensed
obligation a verdict, with invertible relations scored direction-agnostically.}
\label{fig:judge_prompts}
\end{figure*}

\subsection{Case Studies}
\label{sec:app-case}

Where \S\ref{sec:app-worked-example} makes the definitions checkable on a
structure small enough to verify by eye, this subsection shows two items taken
unchanged from the runs reported in the paper.
Figure~\ref{fig:case-shipped} follows one item of the 5k training corpus through
the three views that the construction produces: the selected obligations, the
surface descriptions they are allowed to use, and the realized query.
Figure~\ref{fig:case-rubric} contrasts the relational content of questions
realized from the same source graph with and without the rubric.
The first item comes from the 5k corpus used for the controlled comparison in
Table~\ref{tab:main-results}, the second from the 240-graph GPT-5.2 comparison in
Table~\ref{tab:realization}.

\paragraph{Production item.} In Figure~\ref{fig:case-shipped}, the composition is
carried by the obligation set rather than by the query's length. The query runs
to several sentences, yet the
structure it is required to state is six obligations, three of them pointing at
the answer, with the longest path reaching it in three relational steps.

\paragraph{Source-only and rubric queries.} In Figure~\ref{fig:case-rubric} both
arms received the identical real-name source block, so the difference is the
rubric alone. The source-only query retains Baylson's school attendance but
replaces the other intended links with clues about birth cities, a father's
graduate school, and a neighbouring township. The rubric query expresses all
four selected relations and binds Finck's and Baylson's school references to
the same institution. Preserving the answer target alone is insufficient:
realization can change the relational task rather than
merely rephrase it.

\begin{figure*}[t]
\centering
\begin{tcolorbox}[title={(a) Selected obligations $E_q$ (answer masked as X)}, fonttitle=\bfseries\small, boxrule=0.5pt, colback=white, colframe=black]
\small\raggedright
1.~\textit{Billie Rose Prichard} $\to$ \textit{Monkey Puzzle (film)} \quad acted in \\
2.~\textit{Billie Rose Prichard} $\to$ \textit{Ella Scott Lynch} \quad appeared alongside \\
3.~\textit{Monkey Puzzle (film)} $\to$ \textit{Ella Scott Lynch} \quad stars \\
4.~\textit{Ella Scott Lynch} $\to$ X \quad attended \\
5.~\textit{Rebecca Smart} $\to$ X \quad educated at \\
6.~\textit{Eirene Mort} $\to$ X \quad attended

\medskip
$\Pi_q$: \textit{Billie Rose Prichard} is one entity across 1--2,
\textit{Monkey Puzzle} across 1 and 3, \textit{Ella Scott Lynch} across 2--4.
Profile: $b{=}3$ (obligations into X), $d{=}3$ (\textit{Billie Rose Prichard}
$\to$ \textit{Monkey Puzzle} $\to$ \textit{Ella Scott Lynch} $\to$ X),
$\kappa{=}2$ (the cycle 1--2--3), two-level convergence at
\textit{Ella Scott Lynch}. Answer $a$: \emph{St Catherine's School, Waverley}.
\end{tcolorbox}
\begin{tcolorbox}[title={(b) Surface descriptions licensed for those entities}, fonttitle=\bfseries\small, boxrule=0.5pt, colback=white, colframe=black]
\small\raggedright
\textit{Monkey Puzzle (film)}: ``2008 Australian feature film about a group of
friends who get lost in the wilderness'' \quad
\textit{Billie Rose Prichard}: ``Australian actress on stage and screen, and a
hip-hop musician'' \quad
\textit{Ella Scott Lynch}: ``Australian actress with notable roles in legal drama
series and a Channel Nine mini-series'' \quad
\textit{Rebecca Smart}: ``Australian actor'' \quad
\textit{Eirene Mort}: ``educator, born in the 1870s''
\end{tcolorbox}
\begin{tcolorbox}[title={(c) Realized query (verbatim)}, fonttitle=\bfseries\small, boxrule=0.5pt, colback=white, colframe=black]
\small\raggedright
An Australian actress on stage and screen, and a hip-hop musician (Actress A)
acted in a 2008 Australian feature film about a group of friends who get lost in
the wilderness (Film A). Actress A appeared alongside an Australian actress with
notable roles in legal drama series and a Channel Nine mini-series (Actress B).
Film A stars Actress B. Actress B attended an institution. An Australian actor
was educated at that institution. An educator, born in the 1870s attended that
institution. Which institution was this?
\end{tcolorbox}
\caption{\textbf{One item of the 5k training corpus in three views.} The
obligations in (a) are the contract obligations $E_q$; the descriptions in (b) are the only
surface material the realizer may use for the non-answer entities, which is why
no entity is named in the query in (c) and the answer is referred to only as
``an institution''. The structural coordinates are computed on the
constructed graph. The item passed edge-level fact
verification (verdict \emph{sound}) and the query-level audit (verdict
\emph{keep}). The rollout model
answered it correctly in 65 tool calls (47 searches, 16 page opens, 2 code
executions): six pages, among them two other 2008 Australian films, were opened
before the licensed film at turn~18, the two actresses at turns~20 and~22, and the
answer's page at turn~24, after which the answer page's alumnae listings were
opened again at turns~28--35. This rollout illustrates multi-step evidence
gathering and cross-checking.}
\label{fig:case-shipped}
\end{figure*}

\begin{figure*}[t]
\centering
\begin{tcolorbox}[title={Source graph (4 obligations, answer masked as X)}, fonttitle=\bfseries\small, boxrule=0.5pt, colback=white, colframe=black]
\small\raggedright
1.~\textit{Steve Kuhn} $\to$ \textit{David Finck} \quad appeared with \qquad
2.~\textit{Symphonica Tour} $\to$ \textit{David Finck} \quad included bassist \\
3.~\textit{Michael Baylson} $\to$ X \quad attended \qquad
4.~\textit{David Finck} $\to$ X \quad graduated from \qquad
Answer $a$: \emph{Cheltenham High School}.
\end{tcolorbox}
\begin{tcolorbox}[title={Condition 1: Source material only}, fonttitle=\bfseries\small, boxrule=0.5pt, colback=white, colframe=black]
\small\raggedright
Starting from Steve Kuhn, identify the city where he was born, then move to David
E. Finck, who was born in another city while his father attended graduate school
at that city's university and was later raised in the same city where Judge
Michael Morris Baylson was born. Baylson attended a particular high school in a
neighboring township---what is the name of that school?
\end{tcolorbox}
\begin{tcolorbox}[title={Condition 2: Source material + rubric}, fonttitle=\bfseries\small, boxrule=0.5pt, colback=white, colframe=black]
\small\raggedright
Which secondary school is jointly pointed to by these clues: the jazz pianist
Steve Kuhn appeared with the bassist David Finck; the Symphonica Tour included
David Finck as its bassist; David Finck graduated from the same school that a
senior U.S. district judge, Michael Baylson, attended---so what is the name of
the shared school?
\end{tcolorbox}
\caption{\textbf{The same source graph realized with and without the rubric.}
Both conditions use GPT-5.2 and the identical real-name source block from one
graph in the 240-graph comparison (Table~\ref{tab:realization}). Without the
rubric, the question shifts to birthplaces, family education, and upbringing
instead of retaining the selected relations. With the rubric, it expresses
all four relations, and ``the same school'' and ``the shared school'' bind
the two school references to one entity. Entity names are retained in these
conditions; production items are de-identified as in
Figure~\ref{fig:case-shipped}.}
\label{fig:case-rubric}
\end{figure*}

\begin{figure*}[t]
    \centering
    \includegraphics[width=\textwidth]{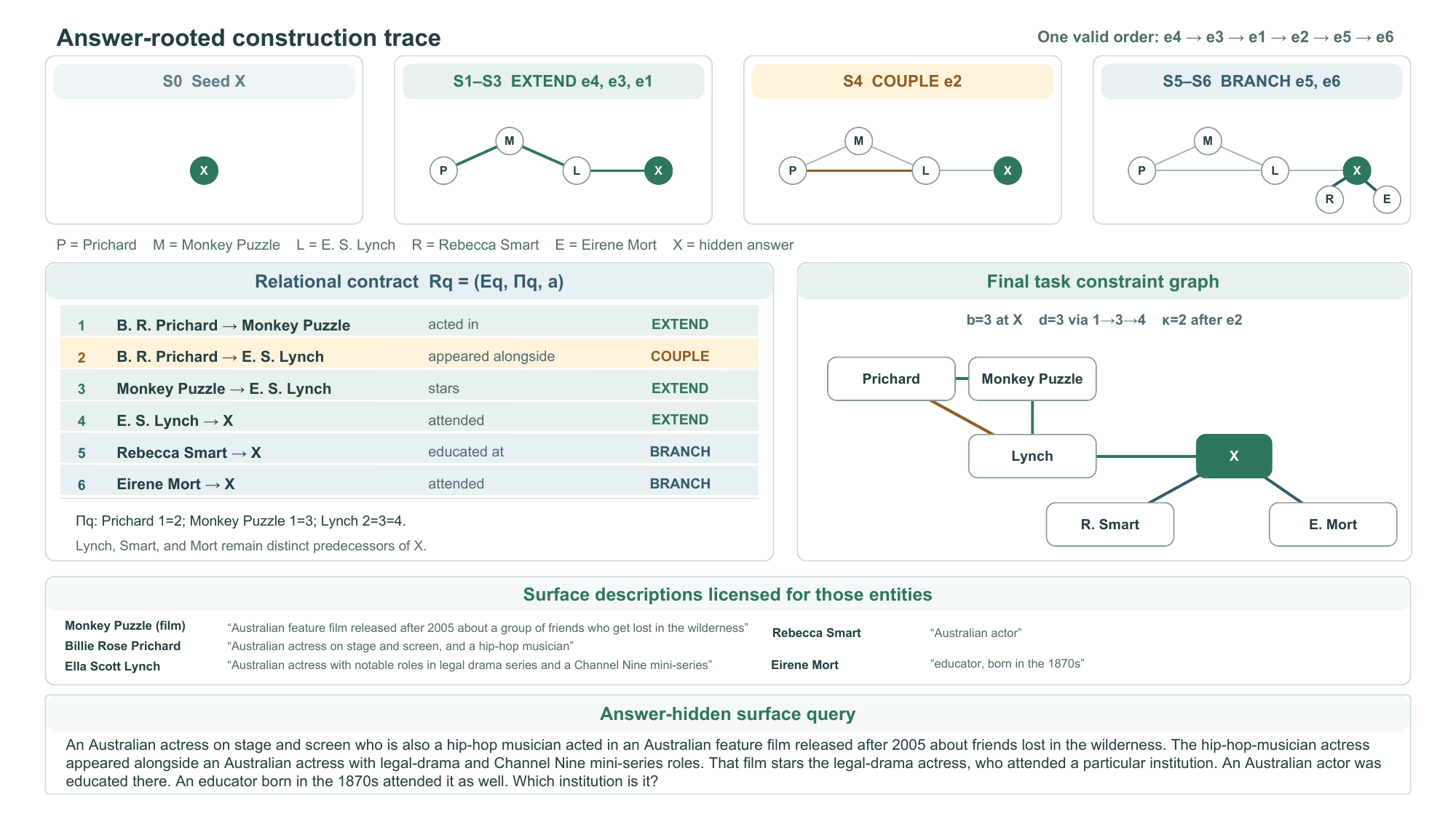}
    \caption{\textbf{A representative CARTA item in aligned construction, contract,
    graph, and query views.} The top row shows one valid answer-rooted construction
    order, $e_4\rightarrow e_3\rightarrow e_1\rightarrow e_2\rightarrow e_5\rightarrow e_6$.
    The contract lists the six verified obligations $E_q$, the identity constraints
    $\Pi_q$, and the hidden answer $a$. The final graph has
    $\phi(G)=(b,d,\kappa)=(3,3,2)$. The bottom rows show the licensed surface
    descriptions and the answer-hidden query.}
    \label{fig:case-study}
\end{figure*}